\documentclass{article} 
\usepackage{iclr2027_conference,times}

\usepackage{amsmath,amsfonts,bm}
\usepackage{newtxtext}

\def\eqref#1{equation~\ref{#1}}

\def\1{\bm{1}}

\DeclareMathAlphabet{\mathsfit}{\encodingdefault}{\sfdefault}{m}{sl}
\SetMathAlphabet{\mathsfit}{bold}{\encodingdefault}{\sfdefault}{bx}{n}

\usepackage{hyperref}
\usepackage{url}
\usepackage{graphicx}
\usepackage[T1]{fontenc}

\usepackage{float}

\title{Auto-evolved Kits for Nucleic Acid Design}

\author{%
  \hspace*{-\tabcolsep}\begin{minipage}{\textwidth}
  \vspace*{0.6em}%
    \centering
    \textbf{Amit Kohli}, \textbf{Ishan Dave}, \textbf{Prabhnoor Sodhi},
    \textbf{Lakshya A Agrawal}, \textbf{Sidharth Sankhe}, \textbf{Karim Elmaaroufi},
    \textbf{Meng-meng Fu},
    \textbf{Matei Zaharia}
    \\[0.5em]
    {\normalfont University of California, Berkeley}
  \end{minipage}%
}

\iclrfinalcopy 
\begin{document}

\maketitle

\vspace{-1.0 em}
\begin{abstract}

Designing nucleic acids, whether to fold to a particular structure or to bind a target molecule, is a challenging combinatorial search problem. Moreover, validating designs is itself difficult; it often cannot be done in real time and existing validated designs are relatively few. We present auto-evolved kits: libraries of code automatically optimized by an LLM to help an agent solve a task.
We use recently developed LLM-driven reflective optimization to evolve kits for nucleic acid design. The resulting kits enable AI agents to outperform state-of-the-art methods in inverse RNA folding, DNA sequence design for transcription factor binding, and antisense oligonucleotide (ASO) drug design. Notably, with kits, we solve the decade-old unsolved Eterna100-V1 inverse folding benchmark and retrospectively rediscover Tofersen, an existing FDA-approved ASO for ALS.
\end{abstract}

\section{Introduction}

Nucleic acids are core molecules in biology and increasingly serve as both target and drug in modern medicine~\citep{finkel2017nusinersen, adams2018patisiran, frangoul2024exagamglogene, polack2020safety}. Consequently, the ability to design nucleic acids for a particular function is one of the central challenges in biomedical engineering. Nucleic acid design amounts to finding a sequence of nucleotides that, when composed together, have the desired structure and/or function. It is not a simple task; the search space of nucleic acid sequences is combinatorially large, highly sensitive to small changes, and constrained by biological feasibility. To make matters worse, evaluating whether a sequence is good or bad for a particular task is itself a challenge. In many cases, there is no gold standard way to verify quality outside of wet lab experiments. Moreover, existing wet lab data tends to be sparse and biased toward a particular subset of the search space.

\begin{figure}[ht]
  \begin{center}
  \includegraphics[width=\linewidth]{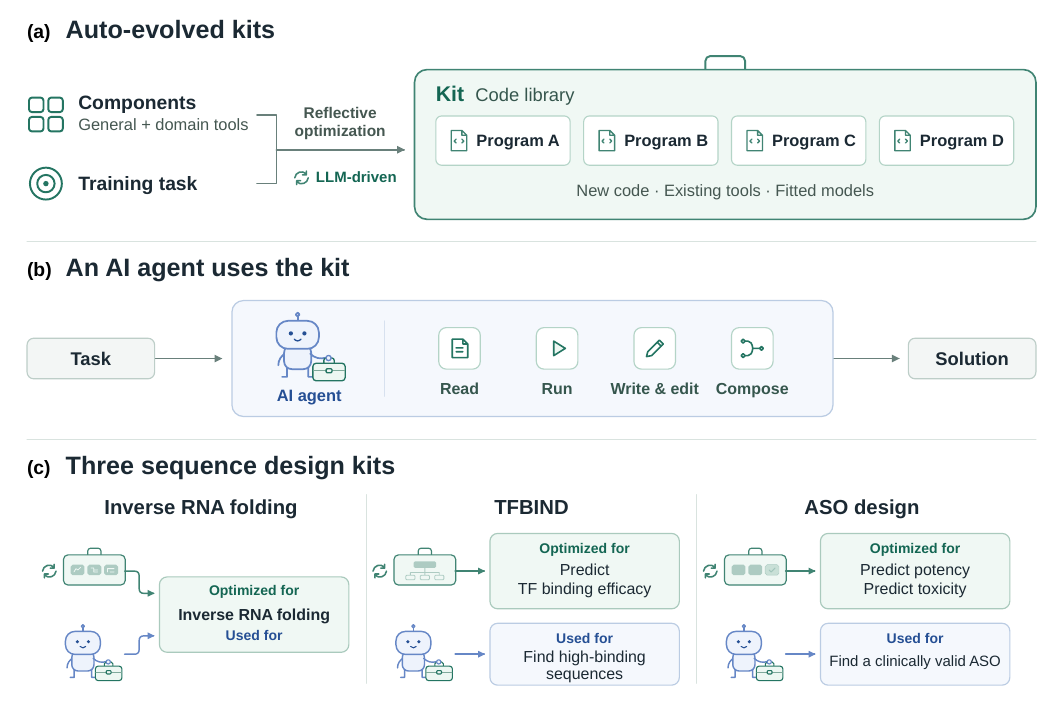}
  \end{center}
  \caption{Auto-evolved kits. \textbf{(a)} A kit is a library of code optimized by an LLM to help an agent solve a task. We give the LLM domain-specific tools and a training task that is
  either the task itself or a related task. It writes programs that include newly written code, existing domain tools, and fitted models. \textbf{(b)} Kits ultimately aid an AI agent for a task. The agent can read, run, write/edit, and compose together programs in the kit to help it accomplish its task. \textbf{(c)} The three kits. Inverse folding has a verifier, so we evolve its kit on the design task itself, the same task the kitted agent then carries out. The other two have no verifier, so each kit is evolved to predict instead. The TF binding kit predicts how strongly a DNA sequence binds a transcription factor, and its agent searches for the strongest binders. The ASO kit predicts potency and toxicity, and its agent designs better ASOs.}
  \label{fig:kits}
  \end{figure}

Traditional approaches struggle in this setting. Hand-written algorithms do not capture the most difficult instances within each task and deep learning models fail to generalize well from the small, biased datasets that are available. In this manuscript, we demonstrate a simple but effective way to make AI agents adept at challenging tasks such as nucleic acid design.
We present \textbf{auto-evolved kits}, libraries of code optimized by an LLM to help an agent solve a task (Fig.~\ref{fig:kits}). 
We evolve kits using recent LLM-based evolutionary reflective optimization systems (e.g., GEPA~\citep{agrawal2026gepa, agrawal2026optimize_anything}, HELIX~\citep{elmaaroufi2026rho}) to compose new code and existing software optimized for the task. 
The resulting kits generalize well from a small amount of data and are instructive: they create domain-specific insights and levers that are useful for an agent.
Thus, when armed with a kit, a \emph{kitted agent} performs exceptionally well on the task, outperforming traditional methods, as well as an agent or kit alone.
By evolving the kit separately and then providing it to an agent, we save considerable cost and time compared to evolving the entire domain-specific agent harness with the agent in the optimization loop.

 We evolve and test kits for three nucleic acid design tasks: inverse RNA folding, DNA design for transcription factor (TF) binding, and therapeutic Antisense Oligonucleotide (ASO) design. 
 In inverse RNA folding (i.e., finding an RNA sequence that folds into a desired structure), computational methods have yet to match human performance. The best computational methods, including hand-written Monte Carlo-based algorithms and deep learning strategies (e.g., reinforcement learning), cannot fully solve the classic Eterna100-V1 benchmark~\citep{anderson2016principles,koodli2021redesigning} while obeying all sequence constraints. We evolve a kit on just four puzzles and find that the code it creates solves the entire Eterna100-V1 benchmark including sequence constraints, the first computational method to do so since the benchmark was created a decade ago. When provided to an agent, the agent solves 96 of the 100 puzzles in Eterna Hard group 1, each of which has been solved by at most one human besides its author. With 12 hours per puzzle, it solves all 100.
 
 In DNA design for TF binding, state-of-the-art generative models struggle to generalize from small training sets and find the highest binding sequences. By first evolving a kit to predict how well a sequence will bind a TF and then handing that kit to an agent, we achieve state-of-the-art results on the TF Bind 8 dataset, achieving a median normalized binding score of 0.912 compared to the next best published method of 0.873. Moreover, the agent with the kit only needs to consider a few sequences before finding the highest binding ones, outperforming an agent without one.
 
In ASO design, existing methods struggle to predict ASO potency. Moreover, standard ASO design tools forsake search altogether by considering only a few different design types that can be brute force evaluated and ranked. We evolve a kit to predict the efficacy and toxicity of ASOs over a much larger design space. The kit outperforms an RNA foundational model (RiNALMo~\citep{penic2025rinalmo}) fine-tuned on screening data and, when given to an ASO search agent, rediscovers Tofersen, an existing FDA approved drug for amyotrophic lateral sclerosis (ALS)~\citep{miller2022trial}.

Even with the impressive capability they confer to agents, our kits cost only around \$20-80 in tokens and take less than a day to evolve. Moreover, agents that use them achieve state-of-the-art results on the aforementioned benchmarks at a cost of \$0.46 per search run on TF Bind, \$1.70 per ASO design run, and \$7 to solve Eterna100-V1. This is in stark contrast to evolving the entire agent harness with the agent in the optimization loop. With the same optimization parameters as our kit evolutions, we estimate that this would cost roughly 10-20x more in tokens and take about 3-5x longer. Thus, with their cost effectiveness, simplicity, and notable performance, we believe that auto-evolved kits could be a general approach to solving challenging scientific computing problems with AI agents.

Our contributions are summarized as follows:

\begin{enumerate}
    \item We introduce auto-evolved kits: libraries of code automatically optimized by an LLM to help an agent solve a task.
    \item We demonstrate that the agents with kits outperform state-of-the-art methods across three nucleic acid design tasks.
    \item We show that kits can be evolved for tasks with or without a verifier, and provide recipes for how to build them.
\end{enumerate}

We provide code, evolved kits, and experimental details in our \href{https://github.com/apsk14/autokit}{codebase}.

\section{Auto-evolved Kits}
\label{sec:kits}

An auto-evolved kit is a library of code automatically optimized by an LLM to help an agent solve a task (e.g., nucleic acid design). A kit contains executable programs; it can be run, edited, composed, and read by an agent. If the task has a verifier, the kit can be optimized directly for the task itself. If not, the kit can be optimized with a related training task that is easier to verify. This section describes a recipe that produces kits for nucleic acid design, including when no computational verifier exists for the primary task. 

\subsection{Choosing a kit training task}
To begin, one or more training tasks must be chosen to evolve the kit. 
These tasks give the kit its identity by defining what exactly the kit does and what type of programs it contains.
They must produce a score for a kit that determines whether that kit is more suitable than another. 
These tasks may or may not be the same as the primary task of interest.
For example, the primary task for inverse RNA folding is to find a sequence that folds into a particular structure according to a folding engine. 
Here we can define the kit training task as the same as the primary task: inverse folding. This means that the kits themselves will be inverse folding algorithms. This direct correspondence between primary task and training task is enabled by the presence of a gold standard folding engine. It acts as a judge for the quality of the kit and thus can be used to optimize it.

In other cases, the training task may differ from the primary task, but should be sufficiently related such that a kit evolved for it still provides value for the primary task. 
In ASO design, the primary task is to find ASOs that are likely to succeed clinically. However, unlike the inverse folding example, there is no computational gold standard verifier of ASO quality. Thus, there is no judge to guide optimization of an ASO design kit. 
Instead, a kit can be evolved to predict the potency and toxicity of an ASO. 
This is possible due to the availability of ASO screening data, which has experimentally measured efficacy and toxicity for a limited number of ASOs. The data serves as the judge that can guide optimization of an ASO scoring kit.
Although it is not evolved directly for ASO search, the kit evolved on ASO scoring contains programs that provide insight into what makes a good ASO, and can later be used to perform the primary task: search.

\subsection{Assembling kit components}
Once training tasks are selected, the next step is to assemble the raw components that will serve as the building blocks for the kit. These are software packages, datasets, algorithms, deep learning models, and other tools or resources that can prove valuable for the task. These components can be hand selected, which offers an opportunity to inject domain expertise via their curation. Alternatively, they may be gathered automatically by a search agent, which uses the task to find relevant components. In nucleic acid design, we collect components such as thermodynamic modeling tools (e.g., folding engines), databases of sequence motifs associated with protein binding, and sequence alignment tools such as BLAST~\citep{altschul1990basic}.

These tools are assembled and abstracted into a \texttt{core.api} where they may be called within a single environment. Aside from evolving kits, this \texttt{core.api} is itself a useful set of tools for a domain-specific agent. We explore this baseline but also show that, for our applications, evolving a kit from \texttt{core.api} first outperforms handing the tools directly to an agent. 

\subsection{Evolving a kit}
The final step is to evolve the kit itself. 
This involves crafting novel code, composing together raw components, and orchestrating a cohesive library that performs well on the training tasks. To that end, we employ reflective optimization, an LLM-driven optimization method that is able to reason about and propose text artifacts like code. 
This makes the search over programs rational, and it also admits a broader class of training tasks; classical optimization needs a smooth real-valued objective function, whereas these methods can also learn from text feedback such as descriptions and execution traces.

We use two recent reflective optimization methods, GEPA~\citep{agrawal2026gepa} and HELIX~\citep{elmaaroufi2026rho}, due to their evolutionary approach, which yields multiple diverse programs optimized for the training task. This property is desirable because it endows the kit with broader capabilities for the primary task.
For example, when we deploy GEPA to evolve a kit for inverse folding, it produces a diverse set of inverse folding algorithms. When run collectively as a kit, they are capable of solving the Eterna100-V1 benchmark.

To use these methods, we provide them with the \texttt{core.api}, verifiers or datasets, and a program form that they must evolve. This program form is determined by the training task. For example, in inverse RNA folding, where the training task is inverse folding itself, we enforce the program to have a \texttt{design} function that takes in a structure and returns a sequence. But in TF Bind and ASO design, the training task is to score an attribute of a sequence (e.g., potency). Consequently, their program forms must have a \texttt{score} function that assigns a real number to a sequence. 

Finally, many tasks, such as ASO design, rely on evolving programs from data, rather than an oracle function. To that end, we add a module to the reflective optimization that allows us to evolve a fitted component (e.g., a machine learning model). In addition to the core program form and any helper functions, each evolved program may have an optional \texttt{fit(data)} function. The \texttt{fit} function is the only place the program may read training data, so any model trained on that data must be trained inside \texttt{fit}. It returns a state object that can be used by the main program. This separation allows the evolved program to easily be refit to new data and encourages modular approaches with fitted models as a subcomponent.

\subsection{Using a kit}
In cases where the kit was directly optimized for the task, the kit can be run immediately or orchestrated as part of a larger system. For inverse RNA folding, we demonstrate the kit can solve inverse folding problems itself but also be orchestrated by a solver agent for even greater ability.
In cases where the kit was evolved on different objectives than the primary task, the kit can be used as a component in a larger scheme to help with the task.
In the TF Binding and ASO design tasks, the kit is evolved to score candidate sequences, not search over them. Searching is done by an agent that is equipped with the scoring kit. It can use the kit to get feedback on a proposed sequence and even read the kit's source programs to understand what makes a quality candidate.

Another potential utility of kits is to interpret their contents. We have observed that kits we evolve often learn domain-specific knowledge or properties of the task that are encoded in an interpretable manner. This is in part due to the raw components themselves being interpretable or physically-grounded but may also be a property of the LLM generation used in reflective optimization. For instance, in the kits we evolve for inverse RNA folding, we see a variety of intuitive search strategies. One program finds the part of the structure that is folding incorrectly, redesigns just that region on its own, and then puts the fix back into the full sequence to check it. Another learns which stems tend to work well together in successful designs and recombines them into new candidates (Sec.~\ref{sec:rna:inside}, Fig.~\ref{fig:rna:kit}). 

Further experimental details on our kit evolution recipe for each example are in Sections~\ref{sec:rna:kit}, \ref{sec:tf:kit}, and \ref{sec:aso:kit}. Additionally, a deeper look at what these kits actually contain and how an agent orchestrates them is explored in Sections~\ref{sec:rna:inside}, ~\ref{sec:tf:inside}, and ~\ref{sec:aso:inside}. Finally, the kits and the code used to evolve them are available in our \href{https://github.com/apsk14/autokit}{repository}.

\section{RNA Inverse Folding}
\label{sec:inv_rna}
RNA inverse folding is the task of finding an RNA nucleotide sequence that folds into a prescribed structure. Successful inverse folding enables a wide variety of bioengineering goals ranging from improving mRNA vaccines~\citep{leppek2022combinatorial} to creating RNA enzymes~\citep{yamagami2019design} (e.g., ribozymes). However, it is a challenging task. There are 4 choices of base per sequence index (A,C,G,U), which means a search space of $4^N$ possible $N$ nucleotide long RNA sequences. Moreover, many practical RNAs have constraints on the number of certain bases or require certain indices to have certain bases ``locked'' in. With such constraints, inverse folding becomes an NP-hard problem~\citep{bonnet2020designing}.

 Eterna is a standard benchmark for the inverse folding task~\citep{lee2014rna}. It comprises a series of human-made inverse folding problems or \emph{puzzles}. The primary task of each puzzle is to find a sequence that, when run through an RNA folding engine, has a prescribed secondary structure. Additional sequence constraints may be added (e.g., a maximum number of G and C nucleotides). The initial set of 100 puzzles, known as Eterna100-V1~\citep{anderson2016principles} has been solved by many human players. A recent algorithm solves all 100 puzzles, but its solutions do not obey the sequence constraints that 70 of them carry~\citep{cazenave2026montparnasse}. The Eterna Hard group~1 is another set of 100 puzzles that is a tier higher in difficulty: each puzzle has been solved by at most one player besides its author. 

Here we demonstrate that a kit evolved on just 4 Eterna100-V1 puzzles solves the entire Eterna100-V1 benchmark while obeying all sequence constraints. Moreover, when the kit is provided to an AI agent, the agent solves all but 4 Eterna Hard group~1 puzzles.

\subsection{The kit}
\label{sec:rna:kit}

Per the recipe from Sec.~\ref{sec:kits}, we begin by formalizing our objective. With access to a folding engine---specifically ViennaRNA 1.8.5~\citep{hofacker2003vienna}---our objective is the same as the primary task: find a sequence that folds into the desired secondary structure
and matches any sequence constraints. 
To have directionality, we pose the objective as minimizing the difference in energy it would take to fold the proposed sequence into the desired structure versus its current structure. This is something ViennaRNA can compute, and when 0, indicates that the sequence folds into the desired structure (i.e., it is the minimum free energy option). We leave sequence constraints as binary; either they are met or not.

The next step in the recipe is to select the raw components to build the \texttt{core.api}. We assemble a broad library and include overlapping tools, leaving it to the evolved programs to decide which are worth using. The 69 functions it exposes come from four sources: the judge's own library (ViennaRNA 1.8.5), other folding engines and energy models (e.g. ViennaRNA 2 ~\citep{lorenz2011viennarna}, RNAstructure~\citep{reuter2010rnastructure}, EternaFold~\citep{wayment2022rna}), existing inverse-design and sequence-sampling tools, and small utilities for analyzing target structures and candidate sequences. All are exposed as Python functions with shared conventions and documented costs. The judge remains separate from the library: only the ViennaRNA 1.8.5 evaluator decides whether a design is solved, so no tool can change what counts as a solution.

With objective and components in hand, we evolve the kit via reflective optimization. We use GEPA's \texttt{optimize\_anything} interface, whose single-call proposals are efficient enough to search over inverse folding algorithms, each of which may run for up to 30 min per puzzle. To adapt \texttt{optimize\_anything} for our needs, we need to specify a program template, define an evaluation function, and pick instances to evolve the kit over.

We enforced the evolved programs to have, among any other subfunctions, a \texttt{design(target, model, run, rng)} function. The \texttt{target} holds the target structure and constraints, \texttt{model} is the folding engine, \texttt{run} the allowed compute resources, and \texttt{rng} a random seed. This ensures that the designed programs can be evaluated in a consistent manner during evolution. The evaluation function scores each run as accuracy plus a small speed bonus, so that a solve always outweighs any speed gain: accuracy is 1 if the sequence is solved and otherwise at most 0.5 by closeness to the target, and the bonus is $0.15$ times a log-time score (0 if unsolved). It also carries additional side information beyond a one number summary. This information includes which specific base pairs are missed in the target structure and which specific constraints are violated by a program's best sequence. 

Instance selection requires more thought. A natural approach is to evolve a single program that solves all puzzles (e.g., all 100 Eterna100-V1 puzzles). However, we found this approach inefficient, since every candidate must be run on every puzzle. Moreover, it is brittle; different puzzles may require radically different approaches and solves are often highly dependent on the starting seed and any randomness in its search trajectory. Instead, we evolve ``specialists'' on difficult Eterna100-V1 puzzles (p94, p97, p99 and p100), each aiming to solve its one puzzle consistently across seeds. A candidate is run on six seeds: three are visible to the LLM proposer, and three are held out to decide whether a program is kept. Such puzzles tend to combine hard subproblems (e.g., creating an isolated base pair), so a specialist that solves one reliably contains methods for those subproblems. These methods can then generalize to other puzzles. The result is a kit of five specialized solvers: one each for p94, p97 and p99, and two for p100, which was particularly challenging.

\subsection{Results}

For each of the following experiments, methods were given 90 min wall clock time per puzzle and 16 logical CPUs. Agents also get 200 turns and a \$5 spend cap per puzzle. Each method makes a first attempt and up to two retries on puzzles still unsolved. All LLM-based search methods used GPT-6.1 Sol at high reasoning effort through OpenRouter. They were given the same initial prompt as well as a history of previously proposed candidates. 

\subsubsection{Eterna100-V1}

\begin{table}[ht]
\caption{Eterna100-V1 with constraints. Puzzles solved out of 100 by each method on the
first attempt, and after one and two retries.}
\label{tab:rna:e100}
\begin{center}
\begin{tabular}{lccc}
\multicolumn{1}{c}{\bf Method}
&\multicolumn{1}{c}{\bf First attempt}
&\multicolumn{1}{c}{\bf $+$ 1 retry}
&\multicolumn{1}{c}{\bf $+$ 2 retries}
\\ \hline \\
LLM only         &90 &92 &92 \\
Agent (baseline) &99 &99 &99 \\
Kit (no agent)   &{\bf 100} &{\bf 100} &{\bf 100} \\
Kitted agent    &99 &{\bf 100} &{\bf 100} \\
\end{tabular}
\end{center}
\end{table}

\begin{figure}[ht]
\includegraphics[width=\linewidth]{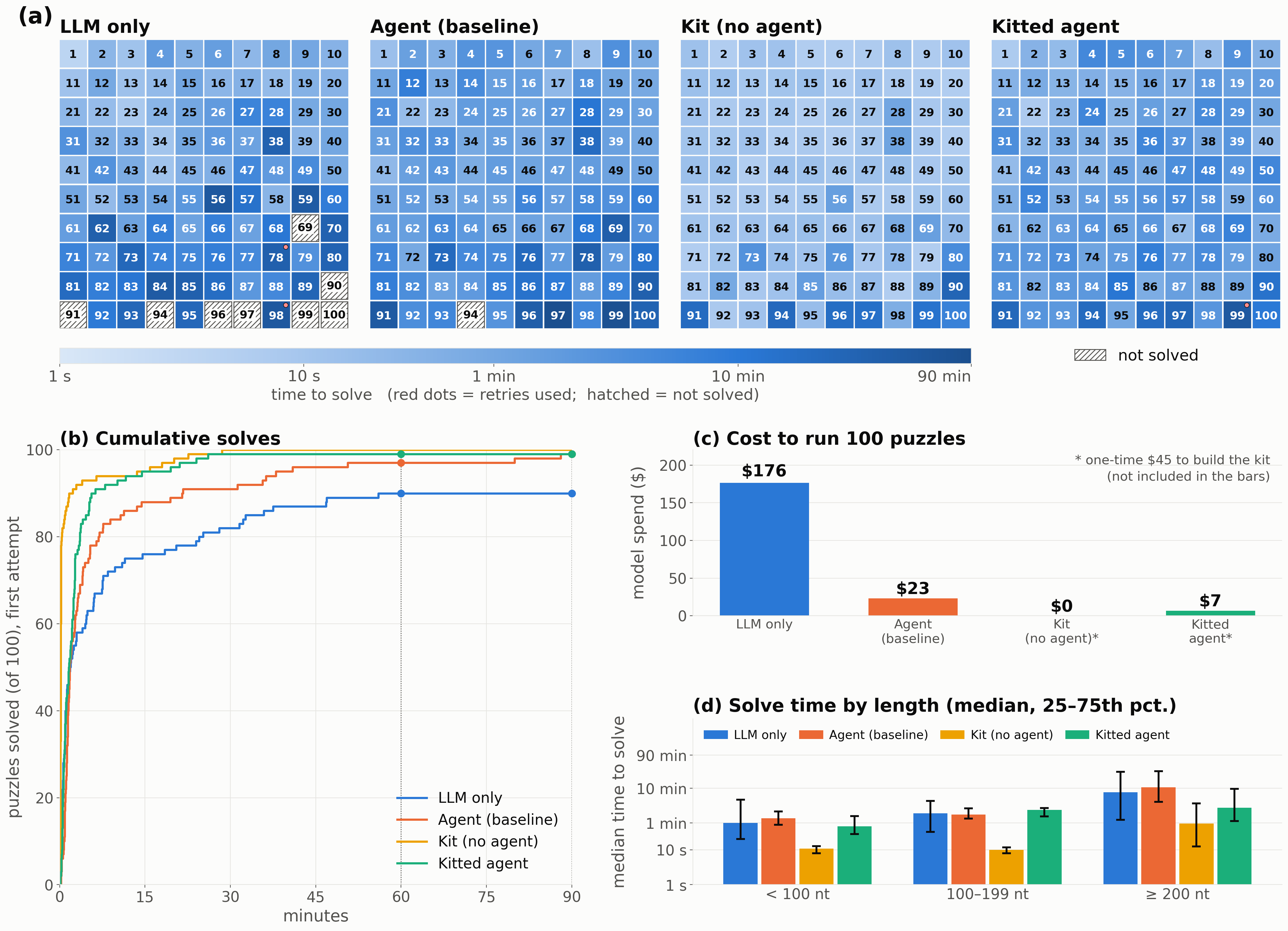}
\caption{Per-puzzle outcomes on Eterna100-V1. \textbf{(a)} Each cell in the grids represents a puzzle in the benchmark, numbered by the puzzle id. Colorbar indicates the time taken to solve the puzzle. Red dots indicate retries needed before a solve (up to two dots). Hatched white cells indicate failure to solve, even after two retries. Shown for all methods. \textbf{(b)} Assuming each puzzle was started at the same time, shows the number of puzzles solved as a function of time for each method (only first tries shown). \textbf{(c)} The cost to run all 100 puzzles with each method. Asterisk indicates an additional cost for evolving the kit. \textbf{(d)} Median solve time by each method stratified by puzzle length. Median is taken over puzzles within each length range. Confidence intervals are from 25th to 75th percentile solve time over puzzles in each length bin.}
\label{fig:rna:grid-eterna100}
\end{figure}

We begin with Eterna100-V1 for which 70 puzzles have sequence constraints and 30 are unconstrained. The longest sequence is 400 nucleotides. These constraints include a maximum number of Gs and Cs, GC pairs, and a minimum number of GU and AU pairs. It also includes locked nucleotide positions which must be a prescribed base (e.g., the 3rd nucleotide must be a C). 

We ran the following methods. \emph{LLM only} proposes whole sequences or edits and submits, with no tools,
code or shell. After each proposal it is told the energy gap above the minimum free energy (MFE), the
base-pair distance to the target, and the MFE fold.
\emph{Agent (baseline)} is an agent in a sandbox
with bash, Python and the \texttt{core.api}. It has no network. It may propose sequences directly
or write and run its own search programs.
\emph{Kit only} are the five kit programs run standalone with no model
calls, counted as one method (with shared compute resources), so a puzzle is solved if any of the five solves
it.
\emph{Kitted agent} is an agent with the kit included in
its sandbox, a one-paragraph description of each
program, and the programs' source. It may run them, read them, copy parts, edit
them, or ignore them. The results are shown in Table~\ref{tab:rna:e100} and Fig.~\ref{fig:rna:grid-eterna100}.

\begin{table}[ht]
\caption{Eterna Hard group~1 with constraints. Puzzles solved out of 100 by each method on the
first attempt, and after one and two retries.}
\label{tab:rna:hard1}
\begin{center}
\begin{tabular}{lccc}
\multicolumn{1}{c}{\bf Method}
&\multicolumn{1}{c}{\bf First attempt}
&\multicolumn{1}{c}{\bf $+1$ retry}
&\multicolumn{1}{c}{\bf $+2$ retries}
\\ \hline \\
Agent (baseline)                 &80 &88 &91 \\
Kit (no agent)                   &68 &70 &72 \\
{\bf Kitted agent}              &{\bf 87} &{\bf 91} &{\bf 96} \\
\end{tabular}
\end{center}
\end{table}

\begin{figure}[t]
\includegraphics[width=\linewidth]{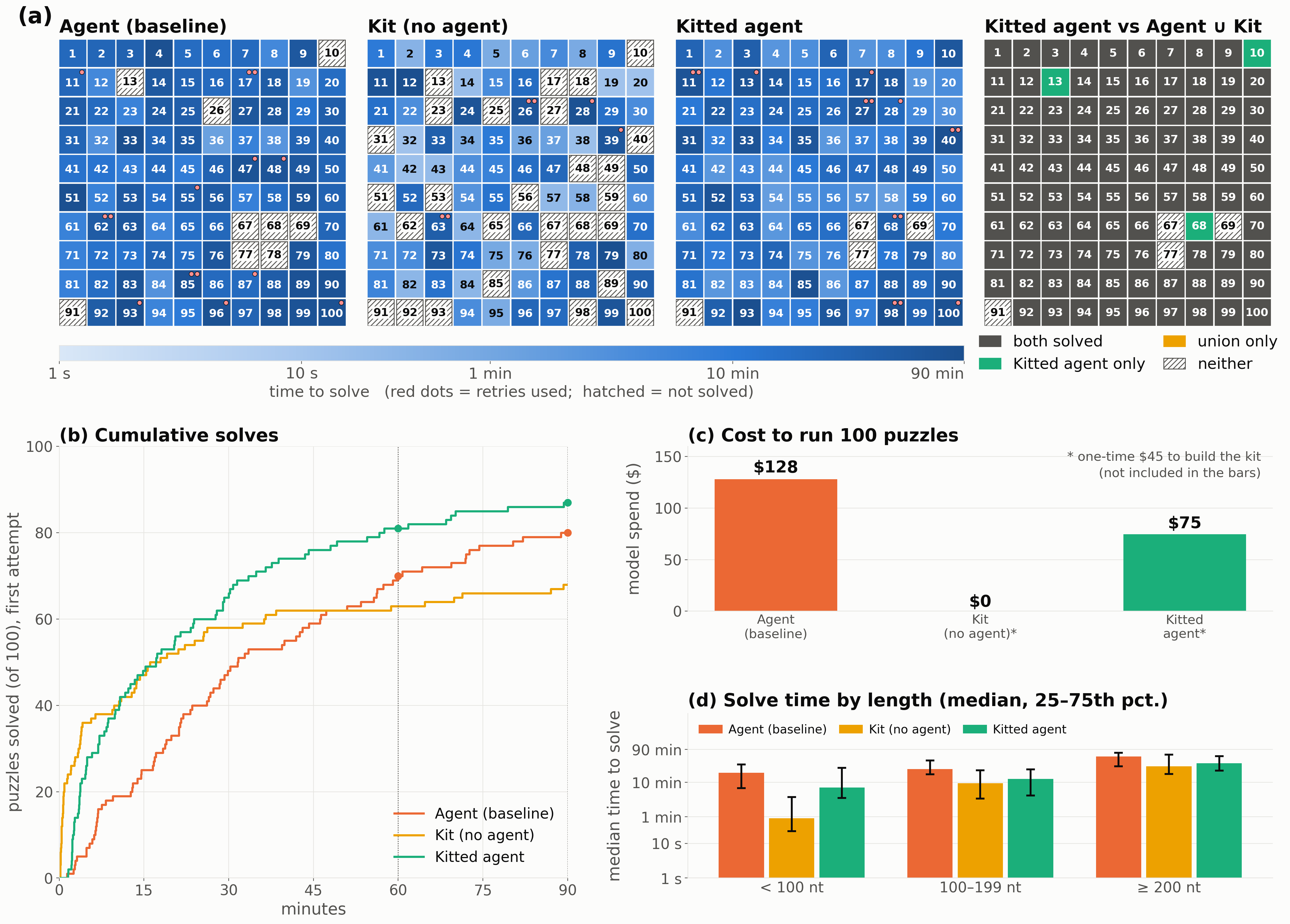}
\caption{Per-puzzle outcomes on Eterna Hard group~1. \textbf{(a)} Each cell in the grids represents a puzzle in the benchmark, numbered by the puzzle id. Colorbar indicates the time taken to solve the puzzle. Red dots indicate retries needed before a solve (up to two dots). Hatched white cells indicate failure to solve, even after two retries. Shown for all methods. The rightmost grid highlights puzzles solved by the kitted agent but not by any of the other methods. \textbf{(b)} Assuming each puzzle was started at the same time, shows the number of puzzles solved as a function of time for each method (only first tries shown). \textbf{(c)} The cost to run all 100 puzzles with each method. Asterisk indicates an additional cost for evolving the kit. \textbf{(d)} Median solve time by each method stratified by puzzle length. Median is taken over puzzles within each length range. Confidence intervals are from 25th to 75th percentile solve time over puzzles in each length bin.}
\label{fig:rna:grid-hard1}
\end{figure}

Figure~\ref{fig:rna:grid-eterna100} (a) summarizes which puzzles each method is able to solve. Despite no coding ability nor access to biophysical tools, the pure LLM did surprisingly well, solving 92 of the puzzles. This captures the LLM's intrinsic understanding of simple folding rules: As tend to pair with Us, Gs tend to pair with Cs, etc. However, it is known that the majority of Eterna100-V1 puzzles are relatively easy to solve with ~5-10 puzzles being significantly more difficult~\citep{koodli2021redesigning}. Next, we see that the baseline agent solves all but one puzzle, p94. The addition of domain-specific tools and the ability to write code enables most of the difficult puzzles to be solved. The one puzzle it misses, p94, is solved by both the kit alone and the kitted agent. Of note, the kit solves all 100 puzzles despite being evolved only on 4 puzzles; the kit is not simply memorizing a tailored approach to those puzzles but rather learning general purpose strategies. The kitted agent solved all of the puzzles as well, and does so faster: on first attempts its mean solve time is 182 s versus 427 s for the agent alone. This suggests that the kit enhances the agent's ability to solve all puzzles. Of note, the kitted agent requires a retry on p99, even though the baseline agent and kit alone did not. This could be due to run-to-run variance: the agent decides how long to run each of the kit's programs, so it may allot too little time to a strategy that would have won.

Figure~\ref{fig:rna:grid-eterna100} (b,c) demonstrate that the kit alone and kitted agent also solve puzzles much faster and cost effectively than the LLM only or baseline agent. The availability of optimized programs means less tokens needed to rewrite from scratch or directly propose sequences. For the kitted agent, the biggest gain in solve efficiency comes on the longest puzzles (Fig.~\ref{fig:rna:grid-eterna100} (d)), which are usually the hardest. This fact adds additional evidence that access to the kit makes an agent better at harder puzzles. We will further reinforce this claim with the Eterna Hard group~1 results.

\begin{figure}[ht]
\includegraphics[width=\linewidth]{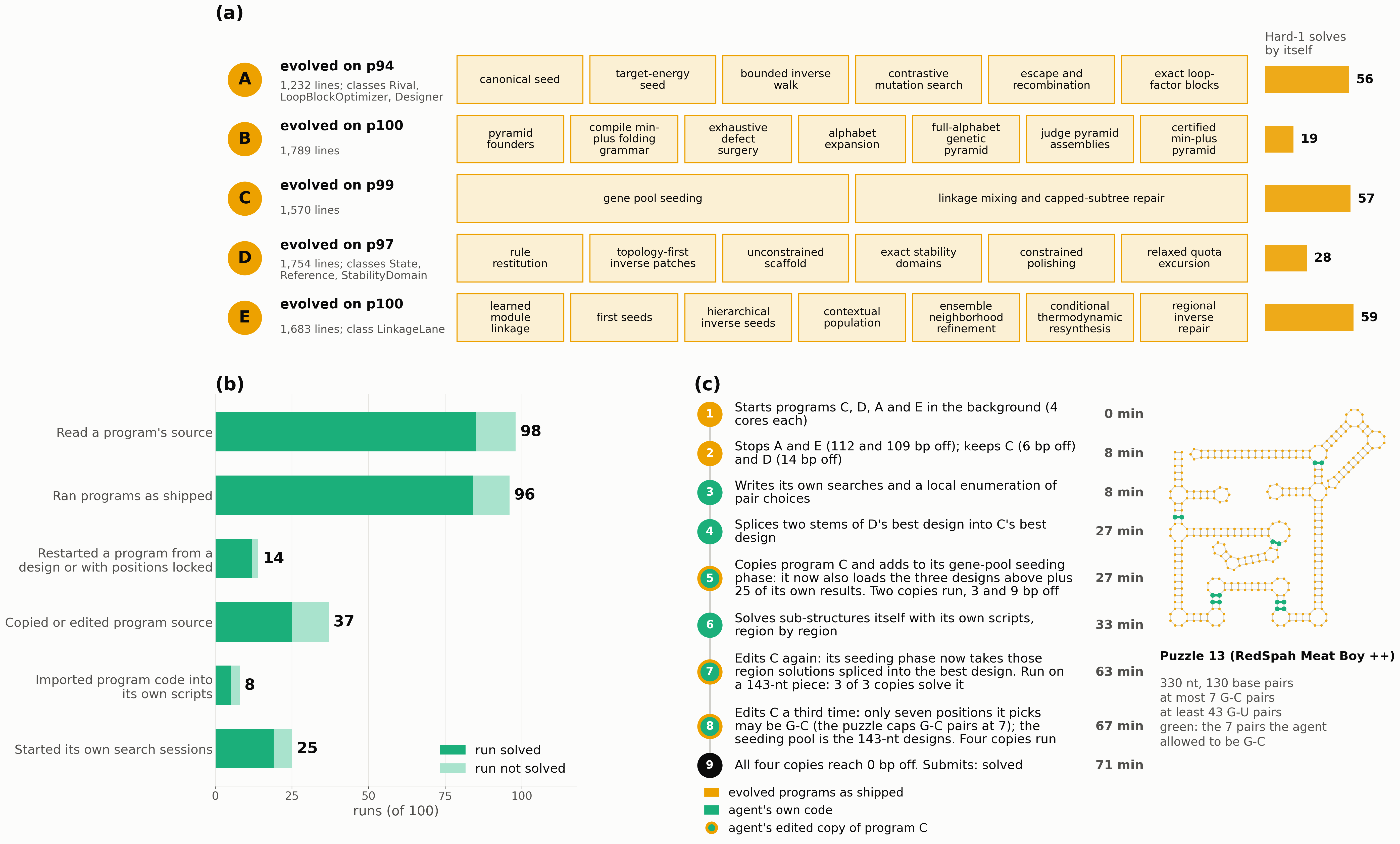}
\caption{Inverse RNA folding kit details. The kit is comprised of 5 inverse folding algorithms evolved on Eterna100-V1 puzzles p94, p97, p99, and p100, labeled A-E. \textbf{(a)} Shows the sequence of substeps taken by each evolved inverse folding algorithm. To the right: the number of Eterna Hard group~1 puzzles solved individually by each algorithm. \textbf{(b)} Graph of how often the kitted agent interacted with the kit in various ways while running on Eterna Hard group~1 (colored by solve status). \textbf{(c)} A trace of an example run of the kitted agent on p13 from Eterna Hard group~1; puzzle shown on the right}
\label{fig:rna:kit}
\end{figure}

\subsubsection{Eterna Hard group~1}
Eterna Hard group~1 is a set of 100 puzzles for which no more than one person aside from the puzzle's creator has solved it. These puzzles are difficult even for humans and provide a step up in difficulty from Eterna100-V1. As with the previous set, these puzzles have sequence constraints and are limited to at most 400 nucleotides.

We ran the same methods as before with the exception of LLM only. Results are shown in Table~\ref{tab:rna:hard1} and Fig.~\ref{fig:rna:grid-hard1}. 
Figure~\ref{fig:rna:grid-hard1} (a) summarizes each method's solves. The baseline agent initially solves 80 puzzles, but after two retries is able to solve 91 puzzles. Once again we see that baseline agent has strong solving capabilities but struggles to solve the most challenging puzzles. Surprisingly the kit alone solves---after retries---72 puzzles despite only ever being evolved on 4 Eterna100-V1 puzzles. This result indicates that the kit learns general purpose solvers that work across a wide variety of puzzles, even ones that are fairly challenging. Perhaps the most notable result is that the kitted agent solves 96 puzzles, more than the union of the puzzles the baseline agent and kit alone solve. This `super-additivity' suggests that the kit is not simply inheriting the capabilities of both methods but synthesizing something new. Section~\ref{sec:rna:inside} and Fig.~\ref{fig:rna:kit} provide a deeper look at how exactly this might arise.

With extended time (720 min per run, no fold cap), the four puzzles left unsolved by the kitted agent in the 90-min protocol (p67, p69, p77 and p91) were solved, p69 on a second attempt. Thus, with extended time, the kitted agent solves all 100 Eterna Hard group~1 puzzles.

Beyond additional solves, the kitted agent also solves puzzles much more quickly and cost effectively than the baseline agent (Fig.~\ref{fig:rna:grid-hard1} (b,c)). 
The kitted agent's median solve time is shorter than the baseline's in every length bin (1131 s vs 426 s under 100 nt, 1443 s vs 756 s for 100--199 nt, and 3369 s vs 2154 s for 200 nt or more). 

Thus, we see that the kit generalizes from only a few examples and, when provided to an agent, gives it emergent capabilities beyond those of the kit and agent alone.

\subsection{Inside the kit}
\label{sec:rna:inside}

Next, we explore what is actually inside the kit and how the agent uses it. 
The kit is comprised of 5 RNA inverse folding algorithms, each evolved on a single puzzle.
Figure~\ref{fig:rna:kit} illustrates the general approaches taken by each algorithm. In Fig.~\ref{fig:rna:kit} (a), notice that each algorithm is composed of sequential substeps, each of which pursues a specific strategy. For example, algorithm A's last substep is an exact, counterexample-guided loop-energy optimizer. It chains the loop-energy decomposition tool from \texttt{core.api}
with a combinatorial optimization solver (CP-SAT) to choose new bases for a group of positions at once. With this combination of domain specific tools, general-purpose software packages, and novel code, we begin to see how these evolved algorithms generalize so well across puzzles.

This modularity becomes particularly relevant to how the agent uses the kit. When solving a puzzle, the agent has a tendency to run multiple algorithms in the kit, rotate solutions between algorithms, write its own code, and even make editing copies of the algorithms tailored to the current puzzle (Fig.~\ref{fig:rna:kit} (b,c)). When looking at a specific trace of the kitted agent on one of the Eterna Hard group~1 puzzles that neither the baseline agent nor the kit alone solve, we see a number of fascinating actions. A notable one is that the agent takes partial solutions created by two different evolved algorithms and splices them together. This chimeric solution is then sent to an edited version of one of the evolved algorithms. It is these types of actions that help us understand how the agent with the kit is able to synthesize abilities beyond the sum of its components.

\subsection{Prior methods}
The field of RNA inverse folding is broad and also covers tertiary (3D) structure. Given the scope of our work, we will only discuss methods that work on secondary structure and benchmark with Eterna. A recently updated work by Eterna's maintainers provides a comprehensive overview of the state of different computational methods on the Eterna100-V1 benchmark~\citep{koodli2021redesigning}. 
The best methods on the Eterna100 benchmark are hand-crafted Monte Carlo-style search procedures~\citep{portela2018nemo,cazenave2026montparnasse,wirecki2024desirna}. These algorithms often share similar core ideas as we see evolved in the inverse folding kit. This is likely because the LLM that proposes the kit programs during reflective optimization is itself trained on classical algorithms such as these. However, these algorithms do not account for the sequence constraints that make the benchmark more challenging. Notably, the Montparnasse algorithm (with 100 processes) solves 99 of the 100 Eterna100-V1 puzzles within 30 min across five passes and puzzle 99 in an additional dedicated run of 5,028 s, but none of its 70 published designs for the puzzles that have sequence constraints obeys them.

Deep learning strategies, including end-to-end learning~\citep{shi2018sentrna}, hybrid CNN and Monte Carlo search~\citep{koodli2019eternabrain}, and reinforcement learning~\citep{runge2018learning} generally perform worse than the hand-crafted methods. This highlights the challenge this benchmark poses for learned systems. However, kits, with their ability to write hand-crafted style algorithms automatically are able to overcome that challenge.

\section{DNA transcription factor binding}
\label{sec:tfbind}

Transcription factors (TFs) are proteins that regulate the transcription of DNA
into RNA by physically binding to certain DNA sites and modulating RNA polymerase. Predicting which DNA sequences bind to a given
transcription factor is a critical task in deepening our understanding of the human genome and how it may be affected by genetic mutations.

This task has a benchmark, TF Bind. It contains wet lab measurements of the relative binding affinities of all possible 8 and 10
length DNA sequence with a set of transcription factors~\citep{barrera2016survey,trabucco2022design}. The TFBind8 instance we use
throughout is the human factor SIX6, a homeodomain protein of the atypical SINE
family, measured by protein binding microarray.
The standard setup provides a subset of these wet lab measurements as an offline training dataset, and leaves the remaining measurements as held out test set.
The primary task, then, is to find the DNA sequences with the highest binding affinity, using the offline dataset as the only source of information; the oracle cannot be queried during the search. 
For additional challenge, the offline dataset is deliberately restricted to the worst-binding sequences, creating a distribution shift between the data a method learns from and the region where the strong sequences actually lie. The usual setting for TFBind8 gives the bottom $50\%$ by measured value and asks methods to submit 128 sequences it predicts will score highest. Those 128 are then scored against the exact oracle, and the protocol reports median normalized value of the submitted set.

We evolve a kit on a surrogate objective: predicting the relative binding affinity between a given DNA sequence and transcription factor. When given to a search agent, this kit enables state-of-the-art performance on the TF Bind 8 benchmark and directly surfaces expected sequence motifs associated with binding in its code.

\subsection{The kit}
\label{sec:tf:kit}

The setting of TF Bind does not have an oracle for predicting how well a particular DNA sequence binds a transcription factor. Therefore, the training task cannot be the same as the primary task, sequence design. Instead, the objective is to build the binding predictor itself. This leads to a simple objective function: the Spearman correlation coefficient between predicted and experimentally-measured binding affinities. This objective function results in kits that map sequence to binding score and rewards those whose scores correctly rank the sequences by their experimental binding affinities.

We take a similar approach in selecting raw components as we do for the RNA inverse folding
task, and additionally vet them to ensure they contain no measurements of the SIX6
transcription factor. The resulting 10 functions come from two sources: the geometry of the
double helix (e.g.\ minor groove width, propeller twist, helical
twist)~\citep{zhou2013dnashape, chiu2016dnashaper, chiu2017genome} and the thermodynamics of
the duplex (e.g.\ stacking free energies, melting temperature, the cost of locally opening
a base pair)~\citep{santalucia1998unified}. All are exposed as Python functions with shared
conventions and documented costs.

For kit evolution through reflective optimization we use HELIX. Its multi-turn proposal
agent and ability to track multi-file repositories make it an attractive option for this
task, which is fairly quick for candidate evaluation and benefits from a multi component
solution. Similar to GEPA, HELIX requires a program template, evaluation scheme, and
instances to evolve over.

Unlike the RNA inverse objective, this prediction task benefits from a kit that has data-driven components that are directly fit on data (e.g., a machine learning model). To accommodate this capability, we use the program form from Sec.~\ref{sec:kits}. In addition to a required \texttt{score(x, state, rng)}, which is the primary function the program must evolve, we include the optional \texttt{fit(seqs, values, rng)} function, where all fitted components live. Recall that this is the only place where pairs of DNA sequences and experimental binding affinities (i.e., \texttt{seqs}, \texttt{values}) may enter the program. Any information from fitted programs enters \texttt{score} via the \texttt{state} variable returned by \texttt{fit}.

Program evaluation follows directly. A program is given a labeled set of sequences to fit
on, and is scored by the Spearman correlation between its predictions and the true values of
a disjoint set of held-out sequences. A second evaluation supplies richer signal.
Alongside the correlation it returns the sequences the program ranked highest and the strong ones it buried, each with the rank the program assigned, so the proposal agent can read a failure as a string rather than as a drop in correlation. 
Those `reflection' sequences are drawn from a
split internal to the program's own labeled data and never from the held-out sequences it
is graded on, because a rank reported against a graded sequence can be inverted through the
agent's own labels to recover the measurement it is supposed to predict.

Instance selection takes advantage of this program form. An instance packages one such
evaluation: a labeled set to fit on and a disjoint set of sequences to score. We first
split the offline dataset into a train and a val pool, then generate 45 instances, each
pairing a random subset of the train pool with a random subset of the val pool. A program
is fit on the train part and scored on the val part, so it is never graded on a sequence
whose measurement it was handed---drawing both sides from one pool would let a program
score well by recall alone. Fifteen instances are visible to the proposal agent, and six of
them, resampled each time, gate whether a proposal is kept. The remaining 30 are held out,
and the optimization rewards programs that achieve the best score on the most of them.

Finally, since there is only a single objective and a single instantiation of the problem
(i.e., a single `puzzle'), the kit is simply the best evolved program: the candidate with
the highest median Spearman coefficient across the held-out instances.

\subsection{Results}
\label{sec:tf:results}

\begin{table}[t]
  \centering
  \begin{tabular}{lrr}
  \hline
  Method & p50 & p100 \\
  \hline
  \multicolumn{3}{l}{\emph{Reference points}} \\
  Best offline sequence, $D(\text{best})$ & 0.439 & -- \\
  Uniform random 128 & $0.441 \pm 0.024$ & $0.947 \pm 0.037$ \\
  Best possible 128 & 0.980 & 1.000 \\
  \hline
  \multicolumn{3}{l}{\emph{Published methods}} \\
  Auto.\ CbAS~\citep{fannjiang2020autofocused}  & $0.419 \pm 0.007$ & $0.910 \pm 0.044$ \\
  MINs~\citep{kumar2020model}                   & $0.421 \pm 0.015$ & $0.905 \pm 0.052$ \\
  CbAS~\citep{brookes2019conditioning}          & $0.428 \pm 0.010$ & $0.927 \pm 0.051$ \\
  BO-qEI~\citep{trabucco2022design}        & $0.439 \pm 0.000$ & $0.798 \pm 0.083$ \\
  REINFORCE~\citep{williams1992simple}          & $0.462 \pm 0.021$ & $0.948 \pm 0.028$ \\
  COMs~\citep{trabucco2021conservative}         & $0.497 \pm 0.038$ & $0.973 \pm 0.016$ \\
  CMA-ES~\citep{hansen2001completely}           & $0.537 \pm 0.014$ & $0.953 \pm 0.022$ \\
  BDI~\citep{chen2022bidirectional}             & $0.595 \pm 0.000$ & -- \\
  Grad.\ Ascent~\citep{trabucco2022design} & $0.609 \pm 0.019$ & $0.977 \pm 0.025$ \\
  Grad.\ Mean~\citep{trabucco2022design}   & $0.616 \pm 0.023$ & $0.986 \pm 0.012$ \\
  Grad.\ Min~\citep{trabucco2022design}    & $0.645 \pm 0.030$ & $0.984 \pm 0.012$ \\
  ROOT~\citep{dao2026root}                      & $0.675 \pm 0.026$ & $0.986 \pm 0.007$ \\
  BootGen~\citep{kim2023bootstrapped}           & $0.833 \pm 0.007$ & $0.979 \pm 0.001$ \\
  N2CE~\citep{yu2026noisier}                    & $0.873 \pm 0.006$ & $0.983 \pm 0.011$ \\
  \hline
  \multicolumn{3}{l}{\emph{Our kit}} \\
  Agent + black-box kit & $0.891 \pm 0.012$ & $0.991 \pm 0.013$ \\
  Thompson sampling + black-box kit     & $0.901 \pm 0.006$ & $0.987 \pm 0.008$ \\
  GP-EI + black-box kit               & $0.909 \pm 0.005$ & $0.987 \pm 0.008$ \\
  Kitted agent           & $0.912 \pm 0.007$ & $0.980 \pm 0.010$ \\
  Exhaustive search     & $\mathbf{0.923}$  & 1.000 \\
  \hline
  \end{tabular}
  \caption{TFBind8 on the standard offline training set (32,898 sequences). Each method submits 128 designs; p50 and p100 are the median and maximum true value of that set, normalized by the full table's range. Published numbers are transcribed from their sources. Every method in the last block searches the
  same evolved kit; all but exhaustive search are limited to only considering 200 of the 65,536 possible sequences.}
  \label{tab:tf:tfbind8_main}
  \end{table}

For each of the following experiments, each method returns 128 candidate sequences and is scored by their median (p50) and maximum (p100) true binding affinity, per the Design-Bench protocol~\citep{trabucco2022design}. 
All LLM-based search agents use \texttt{gpt-6.1-sol}.

Methods are split into three categories. First are reference points: the best score in the offline training set, 128 uniform random sequences, and the best possible 128
sequences. The second category is existing methods published on this same benchmark,
described in Sec.~\ref{sec:tf:prior}. The last category is methods that
search the evolved kit. For these we impose the restriction that only 200 sequences may
be considered, from which a top 128 is selected. This is to prevent a method from simply
enumerating all possible sequences, scoring them with the kit, and returning the best 128
(included as \emph{exhaustive search} for reference). The point of the task is to evaluate search assuming the space is non-enumerable.

We run four such methods, all using the kit, over eight seeds. Two of them---Thompson sampling~\citep{william1933likelihood} and GP-EI~\citep{jones1998efficient}---are
standard Bayesian search methods using the kit as the surrogate. The other two are agent driven searches. Both agents are given 20
proposing turns, 10 sequences per turn. One agent (agent + black-box kit) may call the
kit as an evaluator but may not read its source. The kitted agent is given full
access to every file inside the kit, including its source code and a rendering of its
fitted coefficients, which asks whether understanding the surrogate beats querying it. To prevent enumeration, neither agent is given any other
tool (e.g., shell, interpreter) and is limited to at most 200 calls to the kit.

Results are summarized in Table~\ref{tab:tf:tfbind8_main}. The evolved kit is a high quality surrogate for the true labels, especially for the highest binding sequence. It achieves a Spearman correlation coefficient of 0.7508 against the true values on the held out half of the dataset. Moreover, the top 128 sequences ranked by the kit achieve a median binding score of 0.923, close to the corresponding 0.980 oracle score.

Thus, it is a matter of searching the space with the kit effectively and efficiently. Access to the kit makes the agent a better searcher: reading the kit's files it reaches a median binding score of $0.912$, against $0.891$ for the same agent restricted to calling the kit as a black box. For this relatively simple task, handing the kit to a standard Bayesian optimizer also performs well---GP-EI reaches $0.909$ and Thompson sampling $0.901$. As we show next, however, the agent with the kit arrives at strong sequences in far fewer iterations. All kit-based methods outperform prior published work in median score, though direct comparison can be challenging because each method uses slightly different protocols for search.

\begin{figure}[t]
\centering
\includegraphics[width=0.8\linewidth]{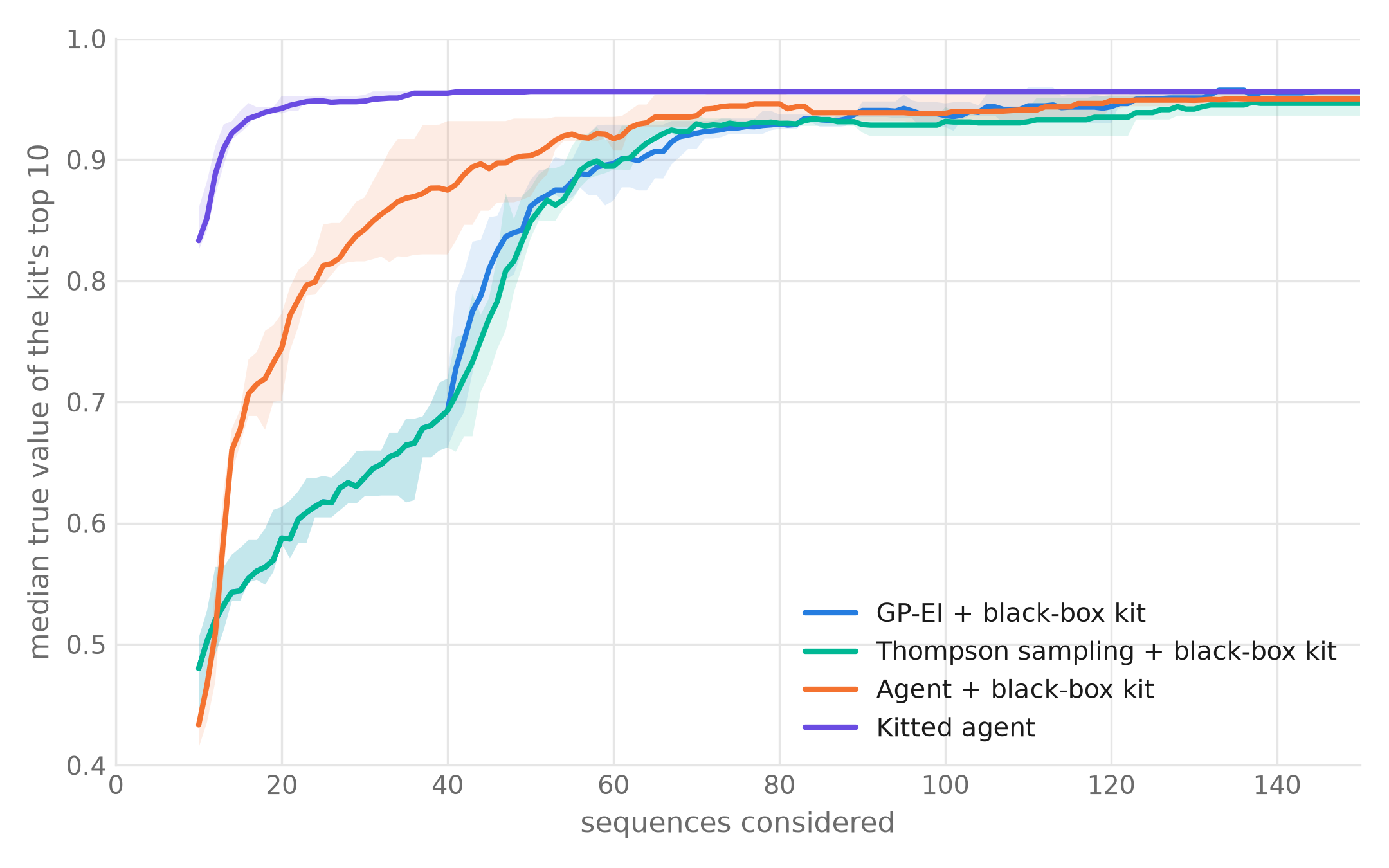}
\caption{Median true binding value of the ten sequences the kit ranks highest, as a function of how many sequences have been considered, on the full training set. Shaded bands are the interquartile range over eight seeds. GP-EI and Thompson sampling coincide over the first 40 sequences because both spend that budget on uniform random probes. All methods continue to 200 sequences; the axis is truncated at 150, by which point they have converged.}
\label{fig:tf:traj}
\end{figure}

A more noticeable improvement with the kitted agent comes in how efficiently it finds top sequences. To highlight this, we plot the median true value of the ten sequences the kit ranks highest against the number of sequences considered (Fig.~\ref{fig:tf:traj}). Notably, the agent with the exposed kit reaches $0.942$ after only 20 considered sequences---two proposing turns---and $0.955$ after 40, while both GP-EI and Thompson sampling stand at $0.588$ and $0.693$ at those same points. It arrives much quicker at top sequences than the other methods, including the agent with the kit as a black box ($0.745$ at 20 sequences), adding additional evidence that exposing how the scorer works improves the searcher. By 200 considerations all four methods converge to within $0.025$ of each other. Reading the kit therefore changes the rate of approach rather than just the final score: the level the agent reaches at 20 sequences takes the black-box agent 73, GP-EI 105, and Thompson sampling 128.

\subsubsection{Shrinking the training data}

To further test the ability of kits to generalize from small datasets, we repeat the previous experiment with smaller and smaller training sets. We report these as fractions of the original training set; each fraction takes the bottom scoring sequences (Table~\ref{tab:tf:ladder}). A new kit is evolved for each training set and provided to each search method.

The kit degrades as training data shrinks, but remains capable well down the ladder: the kitted agent reaches $0.8517$ at 10\% of the original training set and $0.8231$ at 5\%, where the kit is evolved from only 3,290 sequences. Exhaustive enumeration of the kit falls from $0.9233$ to $0.8547$ over the same range. The gap between the two holds near $0.012$ through the top three rungs and widens to $0.032$ only at 5\%, so down to 10\% it is the kit that degrades rather than the search.

\begin{table}[t]
\caption{The kit as the training data shrinks. Each rung is evolved from a blank seed on that rung's data alone. \emph{Exhaustive} scores all 65,536 sequences with the kit and takes the top 128, removing the searcher from the comparison; \emph{Kitted agent} is the budgeted search at 200 considerations. Both columns score the same fitted kit; the eight seeds vary the searcher, not the fit.}
\label{tab:tf:ladder}
\begin{center}
\begin{tabular}{lccc}
\multicolumn{1}{c}{\bf Training data}
&\multicolumn{1}{c}{\bf Rows}
&\multicolumn{1}{c}{\bf Exhaustive}
&\multicolumn{1}{c}{\bf Kitted agent}
\\ \hline \\
50\% &32,898 &0.9233 &0.9115 $\pm$ 0.0070 \\
25\% &16,448 &0.8731 &0.8623 $\pm$ 0.0024 \\
10\% &6,580  &0.8629 &0.8517 $\pm$ 0.0076 \\
5\%  &3,290  &0.8547 &0.8231 $\pm$ 0.0205 \\
\end{tabular}
\end{center}
\end{table}

\begin{figure}[ht]
\centering
\includegraphics[width=\linewidth]{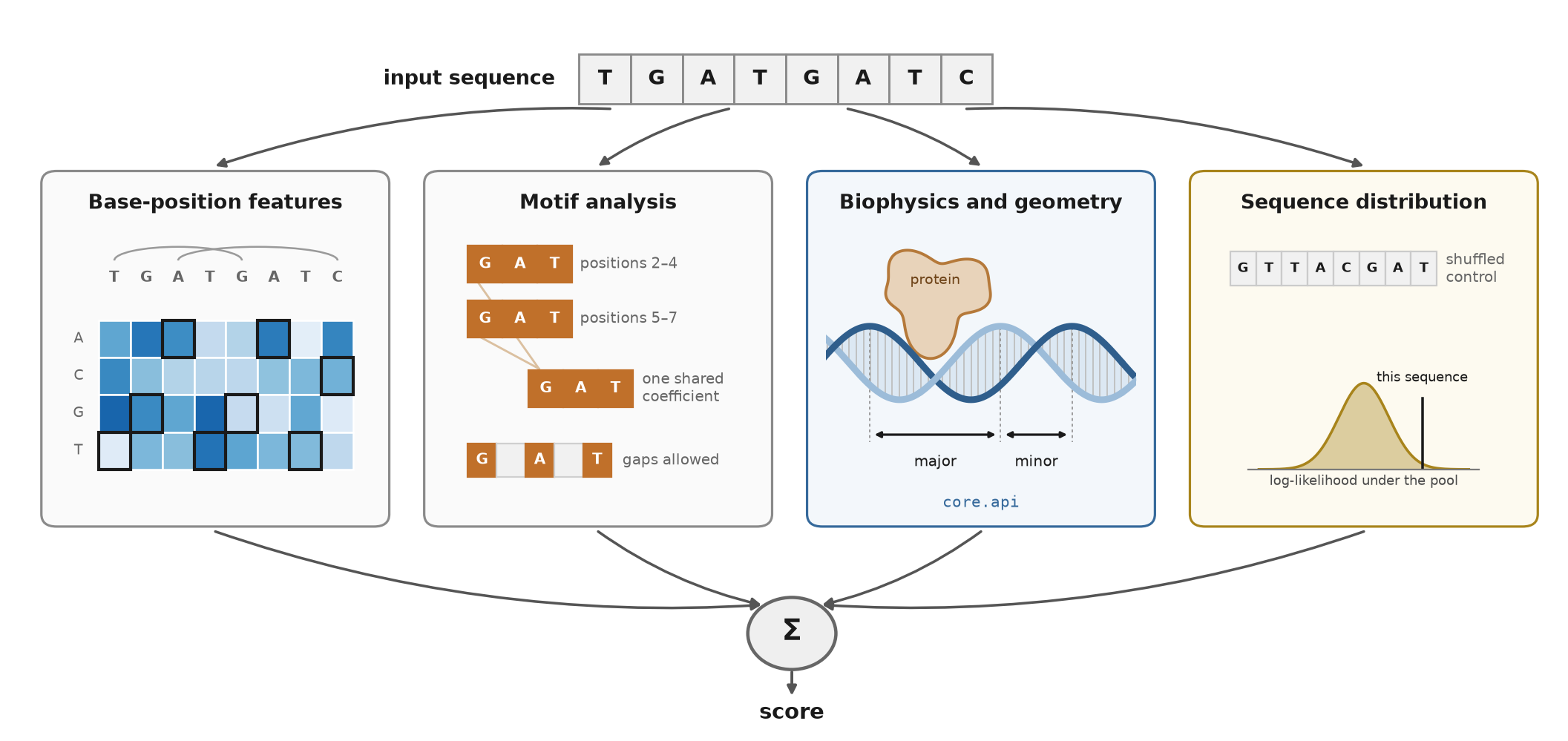}
\caption{The four feature families of the program evolved on the full TF Bind 8
training set, and how each one reads an eight-base site. \textbf{Base-position
features}: a coefficient for every base in every slot, plus coefficients for pairs and
triples of slots. \textbf{Motif analysis}: a coefficient per word, shared wherever that
word occurs and on either strand, gapped words included; no word of all eight bases is
ever given a coefficient, so a site cannot be scored by recognising it from training.
\textbf{Biophysics and geometry}: tables of bare-DNA structure from \texttt{core.api},
from which the program takes minor groove width, propeller twist, electrostatic
potential, roll and helix twist.
\textbf{Sequence distribution}: the site scored against column-shuffled controls and a
backed-off $n$-gram model of the training pool. The four families are summed into one
score.}
\label{fig:tf:kit}
\end{figure}

\subsection{Inside the kit}
\label{sec:tf:inside}

Next, we explore what is actually inside the kit. Because this task poses a single objective rather
than a family of puzzles, the kit at each rung is one program rather than five: the best member of
that run's final frontier. The program evolved on the full training set, Fig.~\ref{fig:tf:kit}, is a linear model
that picks its own invariances. It describes a sequence in two ways at once. One way is
tied to position: which base sits in each of the eight slots, and which bases sit in
each pair and triple of slots. The other ignores position: how often each word of one to
seven bases appears anywhere in the window, gapped words included. Only the second way
generalizes, since a word learned in one slot is learned in all of them, so the program
leans on it and keeps the position features as a correction. How much correction to
allow is a single dial, which the program sets by holding out a fifth of its training
rows and keeping whichever setting ranks them better. Every feature is tied between a
sequence and its reverse complement, so the two always score the same. A few weaker
terms are then added, all turned down as the training set shrinks: two measures of how
unusual a sequence looks beside the training pool, and a smooth model of minor groove
width, twist and base-pair opening cost from \texttt{core.api}, which enters at weight
$0.1$. The one feature the program never gives itself is a word of all eight bases, so
it cannot score a query by recognising it from training. With this combination of domain
specific tools, general-purpose numerical solvers, and novel code, we again see how an
evolved program becomes more than the primitives it was given.

The agent reads the features the kit scores highly and composes sequences that contain
them. At 50\% the kit's two largest coefficients are the \texttt{TA} and \texttt{AT}
dinucleotide steps and its most penalised is \texttt{GC}, and the agent's opening batch is
\texttt{ATATATAT}, \texttt{TATATATA} and six further alternating variants, almost none
carrying a \texttt{GC}. At 10\% the largest coefficient is a count of the \texttt{AT} step,
and the opening batch is \texttt{ACATATGT}, \texttt{ACATATGA}, \texttt{TCATATGA} and seven
more of that shape. It builds in $4.6$ \texttt{TA} or \texttt{AT} steps per opening sequence
at 50\%, against $0.9$ for the black-box agent, which has no description to read.

This aligns with the directly measured binding preference of SIX6. HT-SELEX gives its
consensus as \texttt{YGATAY}~\citep{vorontsov2024hocomoco}, measured independently of the
microarray this benchmark scores against, and the \texttt{GATA} core contains both an
\texttt{AT} and a \texttt{TA} step. The $380$ sequences containing \texttt{YGATAY} on either strand have
median value $0.946$, and they make up $77\%$ of the oracle's true best $128$. The kit never
names the motif, but it recovers the steps that compose it from the bottom half of the data
alone, and that is enough for the agent to build from.

\subsection{Prior methods}
\label{sec:tf:prior}
As with RNA inverse folding, we will restrict our attention to methods that benchmark on TF Bind 8. Many of the methods that do are generally for offline model based optimization, and were evaluated when the benchmark was first published in Design-Bench~\citep{trabucco2022design}. 
The baselines published with the benchmark fall into four groups
\citep{trabucco2022design}. One learns a generative model over sequences
and steers it toward high scores, either by reweighting a variational prior
toward a rising threshold (CbAS, \citep{brookes2019conditioning}; and its autofocused
counterpart, which retrains the surrogate as the design distribution drifts,
\citep{fannjiang2020autofocused}) or by inverting the map from score to
design (MINs, \citealp{kumar2020model}). A second trains a forward surrogate and
ascends its input gradient, differing only in how an ensemble is pooled to
blunt overestimation away from the data (Grad.\ Ascent, Grad.\ Mean,
Grad.\ Min). A third forgoes input gradients and runs a classical black-box optimizer against the learned proxy (CMA-ES, BO-qEI, REINFORCE). A fourth makes the surrogate itself conservative, penalizing its predictions on designs it is adversarially led to favor (COMs, \citealp{trabucco2021conservative}).

Four later methods report on the same protocol. BDI casts the problem as bidirectional distillation between the
offline dataset and a high-scoring design to be recovered
\citep{chen2022bidirectional}. BootGen trains a score-conditioned sequence generator and
bootstraps it on its own highest-ranked samples, screening an oversampled
candidate pool through a proxy before submitting a batch
\citep{kim2023bootstrapped}. ROOT reframes offline optimization as distributional translation, transporting the offline design distribution toward high-value regions \citep{dao2026root}. The strongest published median is N2CE, which
fits an energy model by noise contrastive estimation and samples from it with Stein variational gradient descent \citep{yu2026noisier}.
Readers further interested in the general setting of offline model based optimization may refer to Design-Bench \citep{trabucco2022design} or a recent review \citep{kim2025offline}.

Existing methods largely search against a black-box scorer, and rely on some measure
of its uncertainty to regularize that search against an overfit proxy. Kits address
the same problem from the other side. The kit's score is assembled from simpler
components grounded in biophysics and motif analysis, which makes it harder to
exploit during search, so a method that trusts the kit and simply maximizes it is not
punished for doing so. Indeed, the value of a kit is that a bespoke set of programs
can be evolved for each new task, rather than relying on a single model architecture
to generalize across every scoring task.

\section{Antisense Oligonucleotides}
\label{sec:aso}

Antisense oligonucleotides (ASOs) are short (15 to 25 nucleotide), single-stranded nucleic acids that bind to a target RNA via base pairing. Depending on the goal, ASOs can knock down their targets or modulate the balance of RNA isoforms. In this manuscript, we focus on the former: ASOs that knock down their targets, also known as gapmer ASOs.
ASOs have had notable clinical success, especially for neurological diseases~\citep{finkel2017nusinersen}. However, their design remains a challenge. Aside from selecting the sequence of the ASO (typically complementary to a section of the target RNA), one must select chemical modifications that determine its potency, stability, and toxicity. These modifications can be of the sugar group of a nucleotide, the phosphodiester bond between nucleotides, and a variety of other components. Critically, the choice of modification can be different at each nucleotide, inducing a combinatorially large search space. Existing design tools respond to the combinatorial space by shrinking it until brute force fits, fixing the chemistry outright or reducing it to a few enumerable patterns (Sec.~\ref{sec:aso:prior}). Yet many ASOs fail in clinical trials due to suboptimal potency or unexpected toxicity, meaning that computationally searching the space of ASOs more effectively is an area of need.

As with TF Bind, the ASO task has no verifier, and so we cannot directly evolve a kit to do ASO design. Instead, we evolve a kit to predict the potency and toxicity of an ASO, which can be supervised with screening data. This includes datasets such as the recently released ASO Atlas~\citep{hill2026accurately} for potency and
OligoGym~\citep{rotrattanadumrong2026oligogym} for toxicity, which we describe in Sec.~\ref{sec:aso:kit}. On held-out genes, the potency program in the kit outperforms OligoAI, a fine-tuned instantiation of the RNA language model RiNALMo~\citep{penic2025rinalmo} by 0.108 median per-screen Spearman. Handed to an agent, the kitted agent retrospectively rediscovers tofersen, an FDA-approved ASO for ALS~\citep{miller2022trial}.

\subsection{The kit}
\label{sec:aso:kit}
For potency we use ASO Atlas~\citep{hill2026accurately}, which assembles published ASO screens into one corpus. Its ground truth is percent knockdown of the target RNA measured in cell
culture, and its unit of organization is the screen: one experiment on one target RNA, in one cell
line, at one dose, containing many ASOs. We fit on 1,482 screens holding 135,817 individual ASO
measurements across 259 genes, and hold out 302 further screens, of which we score the 217 whose
target gene appears nowhere in the fit pool. For toxicity we use
OligoGym~\citep{rotrattanadumrong2026oligogym}, which standardizes oligonucleotide datasets across
modalities and covers toxicity endpoints rather than efficacy alone. Its ground
truth is a functional observational battery score (FOB), a behavioral assessment of mice after dosing,
where each score for a given ASO is averaged over several animals. Here the data is organized by patent, each
containing many ASOs against a single target, and there is far less of it: 2,435 molecules across
12 genes in total, of which we fit on 2,008 from 9 genes and hold out 427 from 3.

Both programs are scored on how well they rank molecules rather than on the absolute values they
predict, using the Spearman correlation between predicted and measured values. Ranking is the
operation a designer actually needs, and it is also the only operation the data supports: a
knockdown percentage depends on the dose and cell line of the experiment that produced it, so
absolute values are not comparable across experiments.

We select raw components as before and vet them so that none has seen a measurement from the
datasets we use. The resulting 13 functions cover four kinds of calculation: nearest-neighbour
thermodynamics of the ASO:RNA duplex and of the ASO's own self-structure, which account for the
chemical modifications~\citep{sugimoto1995thermodynamic, kierzek2006nearest, wang2022developing};
partition-function folds of the target window, which give the probability that each base is
unpaired and therefore reachable~\citep{lorenz2011viennarna}; sequence homology to other
transcripts, as a measure of how many unintended sites an ASO could
bind~\citep{altschul1990basic, frankish2023gencode}; and the sequence preference of RNase H1, the
enzyme that performs the cleavage, measured on synthetic randomized-gap
substrates~\citep{kielpinski2017rnase}. Alongside these the kit can do arithmetic on transcript
coordinates, telling a program where in the transcript a site sits, whether it is exonic or
intronic, and how far it is from a splice boundary. Each function is exposed with shared
conventions and a documented cost. As in the other tasks, the judge stays separate from the
library, so no component can reach a measurement. \textit{SOD1}, the gene the design task targets,
is removed from the measurement pool entirely, and \textit{PSD3}, the gene we search in
Sec.~\ref{sec:aso:results}, appears only in held-out test screens.

We evolve with HELIX, for the same reasons as in TF Bind: candidates are quick to evaluate and a
program benefits from being tracked as a multi-file repository. Beyond the Spearman score, the
evaluation function returns text the optimizer can reason about: which ASOs the program ranked
most wrongly, each with its measured inhibition and the rank the program assigned, how much of
each screen's top decile the program recovered, and anything the program printed while fitting.
Seeing which molecules a program misjudged, rather than only that its score fell, is what lets a
proposal target a specific failure.

\begin{table}[t]
  \centering
  \begin{tabular}{lr}
  \hline
  Method & Median $\rho$ \\
  \hline
  \multicolumn{2}{l}{\emph{Published}} \\
  OligoAI (released checkpoint) & 0.4438 \\
  \hline
  \multicolumn{2}{l}{\emph{OligoGym baselines}} \\
  GRU                        & 0.4454 \\
  CNN                        & 0.4235 \\
  MLP                        & 0.4113 \\
  XGBoost                    & 0.3534 \\
  Random forest              & 0.3227 \\
  Transformer                & 0.3197 \\
  $k$-nearest neighbours     & 0.2151 \\
  Ridge (linear)             & 0.2087 \\
  \hline
  \multicolumn{2}{l}{\emph{Our kit}} \\
  Evolved potency program    & $\mathbf{0.5514}$ \\
  \hline
  \end{tabular}
  \caption{Potency prediction on held-out genes. The metric is the per-screen Spearman
  correlation between predicted and measured percent knockdown, taken as the median over screens.}
  \label{tab:aso:potency}
\end{table}

\begin{table}[t]
  \centering
  \begin{tabular}{lr}
  \hline
  Method & Median $\rho$ \\
  \hline
  \multicolumn{2}{l}{\emph{OligoGym baselines}} \\
  GRU                         & 0.6398 \\
  Transformer                 & 0.6109 \\
  CNN                         & 0.6018 \\
  MLP                         & 0.5886 \\
  XGBoost                     & 0.5514 \\
  LightGBM (descriptors)      & 0.5428 \\
  Ridge (descriptors)         & 0.5047 \\
  $k$-nearest neighbours      & 0.4661 \\
  Random forest (descriptors) & 0.4553 \\
  Linear                      & 0.4429 \\
  Random forest               & 0.3823 \\
  \hline
  \multicolumn{2}{l}{\emph{Our kit}} \\
  Evolved toxicity program    & $\mathbf{0.6482}$ \\
  \hline
  \end{tabular}
  \caption{Neurotoxicity prediction on held-out genes. The metric is the per-gene Spearman
  correlation between predicted and measured functional observational battery score, taken as the
  median over the three held-out genes (\textit{ATXN3}, \textit{C9ORF72}, \textit{PRNP};
  427 molecules).}
  \label{tab:aso:tox}
\end{table}

The program form is the one from Sec.~\ref{sec:kits}: a required
\texttt{score(asos, sugars, backbones, targets, conditions, state, rng)}, and an optional
\texttt{fit(records, rng)} where every fitted component lives. As before, \texttt{fit} is the only
place a measurement may enter the program, and anything learned from one reaches \texttt{score}
through the \texttt{state} it returns.

Each screen is one instance for the potency program and each patent is one instance for the
toxicity program. In both cases we split instances so that no target gene is shared between the
data a program is fitted on and the data it is evaluated on. Train is used to fit,
cross-validation within train gates which programs survive during evolution, and validation is
read once at the end to choose the final program among the survivors. All metrics are computed as
the median over instances of the per-instance Spearman correlation.

The kit is therefore two programs, one per objective; each is the candidate with the best validation
score among the survivors of its own run. We lock both before any design run and refit neither, so
every result below comes from the same two fitted states.

\subsection{Results}
\label{sec:aso:results}

First we measure the two evolved programs against published and baseline predictors. Both are
scored on genes that appear nowhere in the pool they were fit on. For potency we adopt OligoAI's own
splits of the ASO Atlas~\citep{hill2026accurately} and evaluate on the subset of its test screens
whose target gene appears in neither train nor validation, leaving 217 screens over 25 genes. Our
comparison is OligoAI~\citep{hill2026accurately} and baselines published in OligoGym~\citep{rotrattanadumrong2026oligogym}. For toxicity
no released splits exist, so we construct our own, holding out three genes from the OligoGym
neurotoxicity panel and comparing against the same baselines. Every method in both
comparisons is fit on the identical pool and scored once.

Table~\ref{tab:aso:potency} gives the potency result. The evolved program reaches a median
per-screen Spearman of 0.5514 against 0.4438 for OligoAI and 0.4454 for the strongest baseline.
Thus we see that an evolved program built from thermodynamic and alignment primitives beats a fine-tuned
RNA language model on this task.
Table~\ref{tab:aso:tox} gives the toxicity result. The evolved program leads on the median over
the three held-out genes at 0.6482, performing about the same as the strongest baseline, a GRU at
0.6398, and ahead of the remaining families. The available neurotoxicity data is very limited:
twelve genes in total, of which three are held out, covering 427 molecules. We are therefore
careful not to place too much stake in this comparison.

\begin{figure}[t]
\centering
\includegraphics[width=0.8\linewidth]{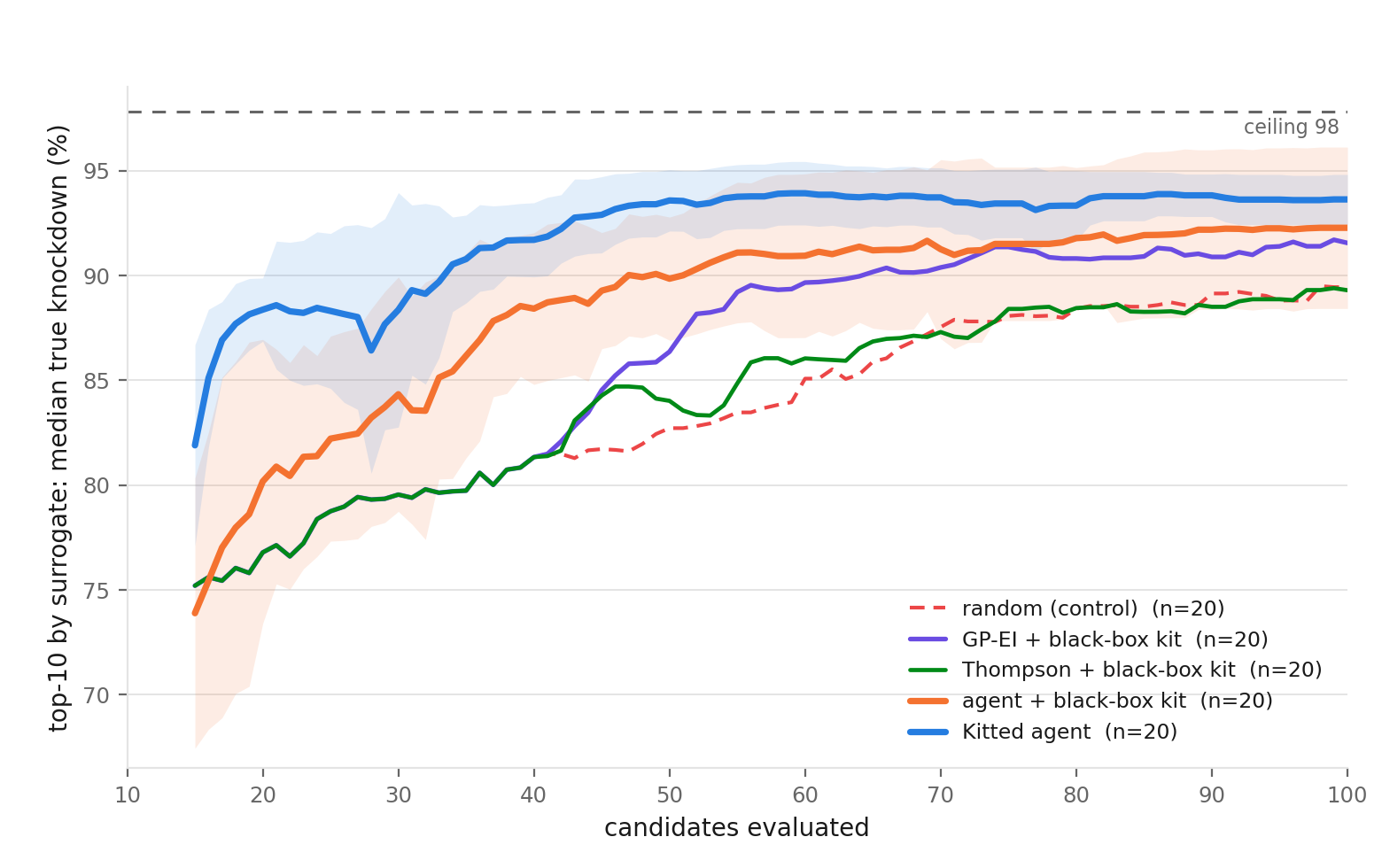}
\caption{Searching a held-out screen. All 2{,}562 ASOs in the \textit{PSD3} screen have a measured
knockdown. Each method has a budget of 100 evaluations
and keeps the ten candidates its scorer ranks highest; the curve is the running median of those
ten molecules' \emph{measured} knockdown, over 20 trials.}
\label{fig:aso:psd3}
\end{figure}

As with TF Bind, a predictor is useful if something can search well with it, so we next ask how
quickly potent ASOs can be found on a held-out screen. We test this on \textit{PSD3}, the largest
screen in the test set, where all 2,562 ASOs carry a measured knockdown and any proposal can
therefore be scored after the fact. Each method gets a budget of 100 evaluations, keeps the ten
candidates its surrogate ranks highest, and is judged on the median \emph{measured} knockdown of
those ten. Because every arm scores with the same evolved kit, this isolates the searcher, not the scorer.

We compare four searchers. The kitted agent reads the kit's scores together with its named
features and per-feature contributions and decides what to evaluate next; the same agent against a
black-box kit sees only the scalar score. Against these we run Gaussian-process expected improvement (GP-EI) and Thompson sampling, and a random control.

Figure~\ref{fig:aso:psd3} shows the result. The kitted agent ends at 93.6\% measured
knockdown against a 97.8\% ceiling, ahead of the same agent against a black-box kit at 92.3\%,
GP-EI at 91.6\%,
and Thompson sampling and random at 89.3\% and 89.4\%. The more informative difference is early.
At 20 evaluations the kitted agent is at 88.4\% while every classical arm sits at 76.8\%, and it reaches
93.6\% by evaluation 50, a level GP-EI has not matched by 100. Thus an interpretable surrogate is searched better than an equally accurate opaque one. The budget is counted in ASOs
evaluated, so what the figure measures is the sample efficiency of each method.

\subsubsection{Retrospective discovery of a \textit{SOD1} ASO}
\label{sec:aso:tofersen}

\begin{figure}[t]
\centering
\includegraphics[width=0.8\linewidth]{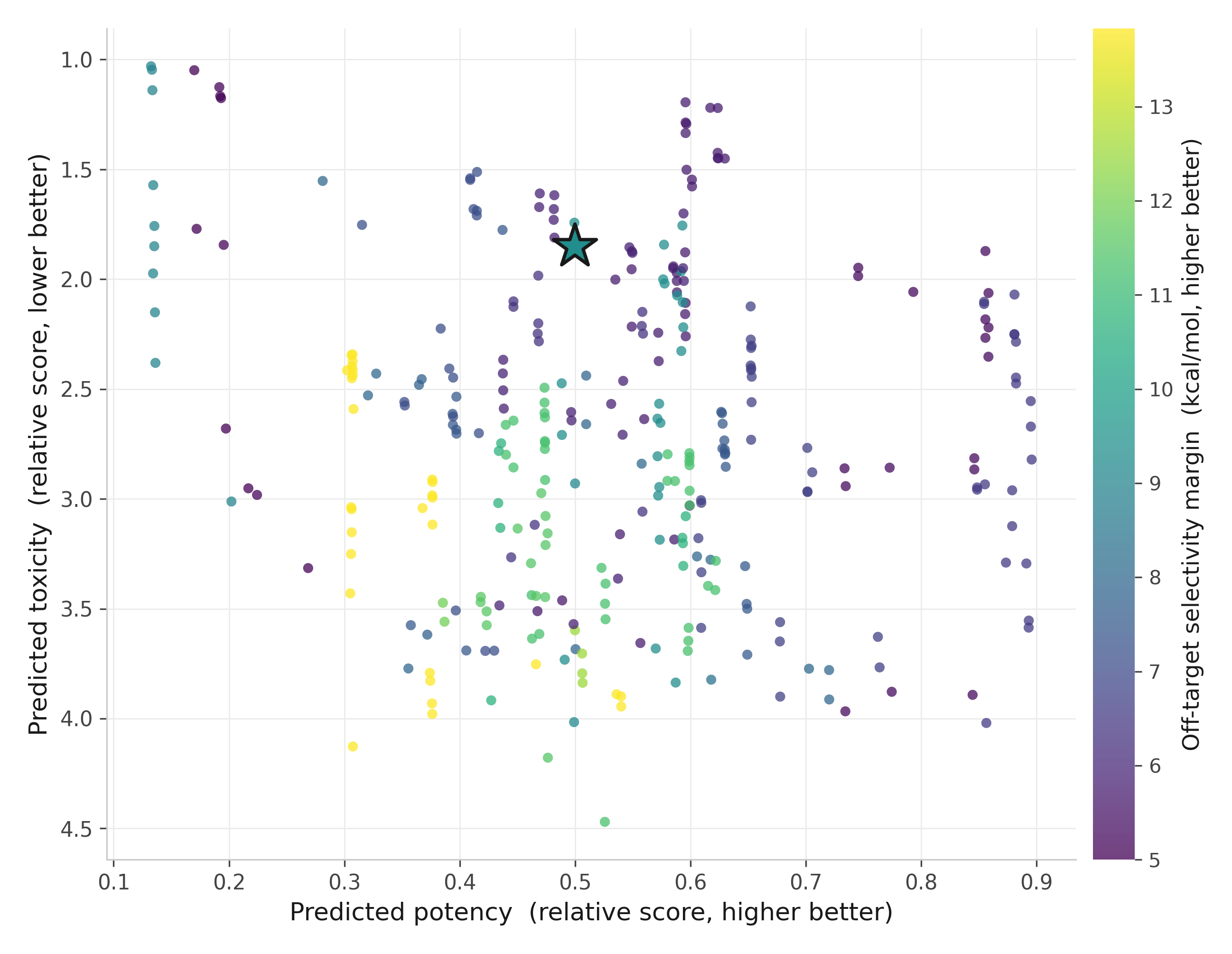}
\caption{Retrospective \textit{SOD1} design, one trial. Each point is a design the agent
submitted, placed by predicted potency and predicted toxicity and colored by off-target
selectivity; better is up and to the right. The star is Tofersen. This set represents the top candidates that have at least 15
phosphorothioate linkages and a selectivity margin of at least 5 kcal/mol. The margin threshold
follows~\citet{hagedorn2018identifying}.}
\label{fig:aso:tofersen}
\end{figure}

As a final test we give the kit to an agent and ask it to design ASOs against human \textit{SOD1}.
Mutations in \textit{SOD1} cause roughly 2\% of amyotrophic lateral sclerosis (ALS) cases, where
the mutant protein drives a toxic gain of
function~\citep{rosen1993mutations}. Tofersen is an FDA approved gapmer ASO that treats these
patients by knocking down \textit{SOD1}~\citep{miller2022trial}. It is a 20-mer with five
2\textquotesingle-MOE sugars on either side of a ten nucleotide DNA gap, and its backbone is
phosphorothioate at 15 of its 19 linkages, the remaining four being left as phosphodiester within
the wings. Because \textit{SOD1} is held out of both the potency and toxicity data
(Sec.~\ref{sec:aso:kit}), neither program has seen a measurement on this gene. The agent is not
told the gene's identity, what it does, or that tofersen exists.

An ASO is defined by two things: its sequence and its chemical modifications. The sequence is the
reverse complement of a window of the target transcript, so a start position and a length fix it.
The modifications are positional: every nucleotide carries a sugar, and every linkage joining two
nucleotides carries a backbone chemistry.

We use the standard symmetric gapmer architecture, in which a block of DNA nucleotides in the
middle, the gap, is flanked by two wings of equal length whose sugars are
2\textquotesingle-MOE. The design choices are then the binding site, anywhere in the \textit{SOD1}
pre-mRNA; the total length, 16 to 20 nucleotides; the wing length, 3 to 5 sugars on each side,
with everything between them forming a gap of at least 7 nucleotides; and the backbone, where each
of the length minus one linkages is either phosphorothioate or phosphodiester. We impose three rules
on the backbone: it must be mirror-symmetric, so a linkage matches the one the same
distance from the other end; every linkage interior to the DNA gap must be phosphorothioate; and
at least half of all linkages must be phosphorothioate. This leaves 2{,}240{,}882 legal designs
over 46{,}110 distinct binding sites, and Tofersen is one of them. It remains a fraction of the
full ASO design space: other sugar chemistries exist, the two wings need not match, and the
backbone need not be symmetric. We restrict the space to stay within the range the training data
covers, since the predictors can only extrapolate so far beyond it.

The design task scores four objectives, not two. Alongside predicted potency and predicted
toxicity, two quantities can be computed outright, so we calculate them rather than learn them. 

The first is off-target selectivity. An ASO binds by base pairing, so any other transcript
carrying a similar stretch of sequence is a potential target, and knocking down the wrong gene is
a known source of ASO toxicity. We search the human transcriptome for sites resembling the
intended one and compute how
much more favorably the ASO binds its intended site than the best of those competitors. The
result is an energy difference in kcal/mol, and higher means the molecule discriminates better.
Because it is a sequence-alignment and thermodynamics calculation, it depends only on where the
ASO binds and how long it is, not on its chemistry, so every design at one site shares one value.

The second is nuclease stability. An unmodified oligonucleotide (e.g., pure RNA) is degraded in the body by nucleases. The standard defense is the phosphorothioate linkage, which replaces one oxygen in
the backbone with sulfur and resists that degradation. We measure stability as the number of such
linkages, read directly off the design. 

The agent gets its own copy of the kit in a sandbox, and can read it, run it, edit it and write
its own code against it. It submits batches of designs to a judge that scores them with a pristine
copy of the kit outside the sandbox, so the agent cannot alter the thing that grades it. We run 10
independent trials of 30 minutes each with no seed designs, so every trial starts from nothing and
finds its own sites. A trial proposes a median of 3{,}123 designs and costs \$1.70, putting the
whole panel at \$16.66.

In this setup, the agent rediscovers Tofersen. In 5 of the 10 trials it proposes the molecule exactly, matching
its binding site, its length, both wings and all 19 backbone linkages, having never been told the
gene's name or that the drug exists. All 10 trials reach the same binding site as Tofersen with the same
length and the same five-MOE wings, and the five that do not land the molecule exactly differ
from it in 2 of its 19 linkages. Figure~\ref{fig:aso:tofersen} shows one trial's designs. Tofersen sits inside the dense
region of the trade-off surface rather than at an extreme of any one axis, which is what a
balanced design looks like here.

\subsection{Inside the kit}
\label{sec:aso:inside}

The potency program is a mixture of three models: a ridge regression on features centered
within each screen, a gradient boosted ensemble on the raw features, and a second boosted
ensemble on the raw features under a custom loss that scores only differences between molecules
measured in the same screen. The second ensemble carries half the prediction, and a sequence
model corrects the ridge term.

Features come from fourteen \texttt{core.api} tools. From the molecule: base composition, runs,
$k$-mers, gapmer layout, sugar and backbone content. From the site: exonic or intronic, coding or
untranslated, distance to the nearest splice boundary, relative position in the transcript.
Accessibility is per-base unpaired probability from a folding tool, summarized over the whole
site, over the DNA gap alone and over each wing. Binding energy is computed three times by three
independent tools and combined with the cost of opening the target site into a net binding term.

The toxicity program is a mixture of two ridge regressions plus one-dimensional response curves.
It uses no trees and calls one tool, optionally. The first ridge reads the molecule regionally:
phosphorothioate placement, immune-relevant motifs including CpG and its methylated form, bases
presented next to a phosphorothioate linkage, the strongest short patch of each base class within
each chemical region relative to that region's own composition, gap-by-wing composition
interactions, and the base composition of each half of the gap and of each wing. The second ridge
adds which base occupies each of the 22 positions nearest the region edges. The two are averaged equally.

\begin{figure}[t]
\centering
\includegraphics[width=\linewidth]{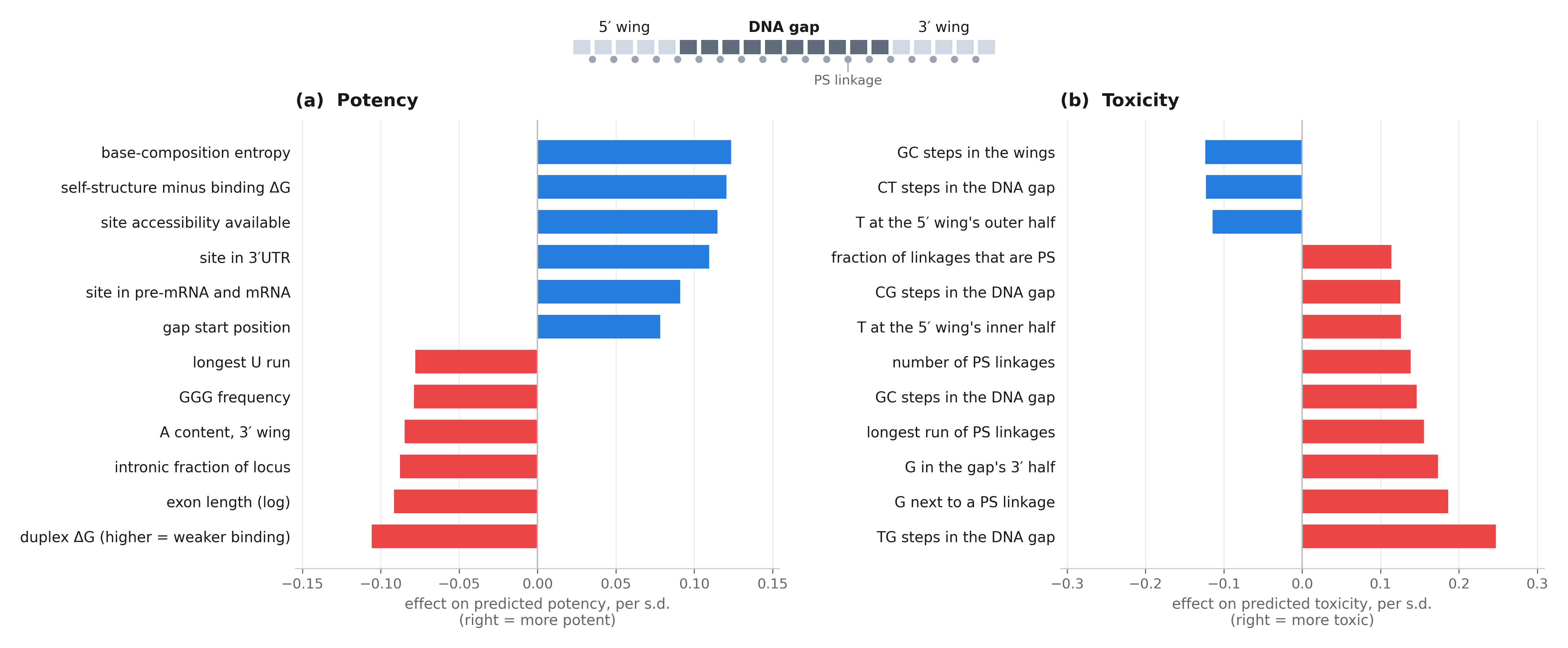}
\caption{What the two programs say makes an ASO potent or toxic. A gapmer ASO is a central
DNA \emph{gap} flanked by two chemically modified \emph{wings}; the gap is what recruits the
cleaving enzyme, and PS denotes a phosphorothioate backbone linkage, the substitution that makes
the molecule resist nucleases. Bars are fitted linear
coefficients, in units of one standard deviation of the feature. Each panel plots the
coefficient as fitted, so the horizontal axis carries the quantity it names; color marks whether
an effect is desirable, which is why it inverts between the panels. (a) The potency program's ridge component. (b) The toxicity program is linear
throughout, so its coefficients describe the whole model.}
\label{fig:aso:kit}
\end{figure}

Figure~\ref{fig:aso:kit} shows the largest coefficients of each program. Toxicity is driven primarily by
two things: the number of Gs in the unmodified central gap of the ASOs and the number of phosphorothioate linkages. The former is unsurprising as G-rich oligonucleotides are known to
bind cellular protein without sequence specificity~\citep{bates1999antiproliferative} and cause toxicity. Where in the molecule a feature sits matters as well as what it is: GC steps raise predicted toxicity inside the gap and lower it in the wings.

On the potency side the linear component favors a structurally
accessible site, a molecule whose own folding is weak relative to its binding energy, a site in
the 3\textquotesingle UTR, and stronger binding to the target. This is consistent with biophysical intuition: a part of the target that is unstructured should be easier to bind to because there is nothing else in the way.

\subsection{Prior methods}
\label{sec:aso:prior}
ASO design work is largely split into two types that interact with each other: methods that focus on scoring ASOs and methods that build multi-objective pipelines to search for ASOs. 

The earliest scores are thermodynamic (e.g., duplex free energy together with target and self-structure) as in OligoWalk \citep{lu2008oligowalk}, and a parallel line scores specificity rather than potency, enumerating and weighting off-target hybridization sites across the transcriptome
\citep{hagedorn2017managing}. Chemistry became a design variable once it was shown that varying the locked-nucleic-acid pattern of a fixed sequence moves potency and tolerability largely independently
\citep{papargyri2020chemical}. Learned scorers followed: ASOptimizer pairs a three-feature linear model with a graph transformer over the modified oligonucleotide \citep{hwang2024asoptimizer}; OligoAI fine-tunes an RNA language model over the ASO, $\pm$50~nt of target context, and per-position sugar and backbone chemistry \citep{hill2026accurately}; and ASOCompass adds monomer-level chemistry encodings together with gene and cell-line context \citep{liu2026asocompass}. ASOCompass reports improvement over OligoAI, but releases neither model weights nor training splits, so we defer direct comparison. The ASO Atlas released with OligoAI is the dataset the newer predictors train and evaluate on \citep{hill2026accurately}. OligoGym standardizes datasets and baselines across modalities and is the first to cover toxicity endpoints, including two neurotoxicity panels, rather than efficacy alone \citep{rotrattanadumrong2026oligogym}. Adjacent mechanisms carry their own scorers, notably exon skipping \citep{chiba2021eskip}.

The second line turns these scores into a selection procedure by building pipelines. ClinASO slides a 20-nt window over SNP-free regions of the target at a fixed 5-10-5 2$'$-MOE gapmer chemistry, then runs a filter cascade and ranks what survives on a composite score \citep{chen2026clinaso}. PFRED enumerates all possible ASO and siRNA $k$-mers \citep{sciabola2021pfred}. ASOG's stated contribution is to make exhaustive enumeration fast and returns a sortable table \citep{kimi2025asog}. ASOptimizer is the clearest case of the pattern: its second stage can rank every candidate only because modification was collapsed to two options at four positions per wing, leaving $256$ chemistry patterns per sequence \citep{hwang2024asoptimizer}.
In these methods, the search space is restricted so that every candidate can be scored by brute force. The space is defined as the set of reverse-complement windows of the target, so start position and length are the only sequence degrees of freedom, and chemistry is either fixed outright or reduced to a small enumerable pattern set. The restriction is what makes exhaustive screening possible. By developing a kit that can score ASOs from a larger combinatorial space and giving it to an agent that can intelligently search that space, we open up the possibility of better pre-screening, especially as more and more diverse ASO data is generated.

\section{Related work}
\label{sec:related}

\paragraph{Reflective optimization.}
Reflective optimization treats a language model as a search operator over text
artifacts scored by a user-supplied evaluator, improving them by reading
execution traces rather than gradients. One line takes the artifact to be the
instructions of a compound program: textual gradients and beam search over
prompts \citep{pryzant2023automatic,yuksekgonul2024textgrad}, the model proposing
and mutating its own prompts \citep{zhang2024proagent,fernando2023promptbreeder},
and declarative pipelines that compile instructions and demonstrations together
\citep{khattab2024dspy,opsahl2024optimizing,agrawal2026gepa}. A second takes
the artifact to be code: FunSearch searches program snippets for combinatorial
constructions \citep{romera2024mathematical}, AlphaEvolve broadens the recipe to
scientific and algorithmic discovery \citep{novikov2025alphaevolve},
ShinkaEvolve targets sample efficiency in program evolution
\citep{lange2026shinkaevolve}, and a related branch evolves heuristics for
combinatorial problems \citep{liu2024evolution,ye2024reevo}. HELIX generalizes this
recipe from a single prompt or function to a whole multi-file repository,
mutated by a tool-enabled coding agent that can write and run its own tests
within one mutation step \citep{elmaaroufi2026rho}. A third searches the
agent scaffold itself --- its control flow, module graph and tool surfaces
\citep{hu2025automated,zhang2025aflow}. Verbal self-critique and iterative
refinement over model outputs preceded all three
\citep{shinn2023reflexion,madaan2023self}.

We evolve our kits with GEPA~\citep{agrawal2026gepa,agrawal2026optimize_anything}
and HELIX~\citep{elmaaroufi2026rho}, in particular because of their flexible
evaluation interface and impressive performance in generating SOTA code in
other domains. Specifically we use GEPA for inverse RNA folding; its single
file optimization means it is fast enough to evolve over long-running inverse
folding programs. For TF binding and ASO design, we use HELIX because it
evolves multi-file repositories, which make good surrogate predictors and
remain modular enough that a searcher can benefit from their parts. That being said, it is possible to evolve kits through other reflective optimization frameworks.

\paragraph{Optimizing agents with tools and skills.}
A related body of work accumulates artifacts for an agent to use later. Harness
learning compiles the prompts, tool surfaces and control flow around a model
from task context~\citep{wei2026evo}, or co-evolves them with the
model's weights~\citep{chen2026co}, and a growing literature packages
reusable procedures as skills and asks when they
help~\citep{xu2026agent,jiang2026sok,jiang2026demystifying}. Earlier
work induces libraries of code. DreamCoder grows a library of primitives by
compressing programs that solve input-output specifications, and trains a
neural recognition model to guide search over
it~\citep{ellis2021dreamcoder}. Voyager accumulates executable skills from
environment feedback~\citep{wang2023voyager}, LATM writes utility functions with
a strong model on a few training demonstrations so that a cheaper model can
call them afterwards~\citep{cai2024large}, and TroVE and CRAFT curate a
task-specific toolset and retrieve from it at
inference~\citep{wang2024trove,yuan2024craft}. In molecular discovery the
artifact is a whole pipeline. Biomni composes tools, databases and software
from a unified biomedical environment into workflows through language-model
reasoning and code execution~\citep{huang2025biomni}, while MolRSI searches
over executable workflows directly, mutating a parent into a child by changing
its representation, architecture or composition of methods, and carrying scores
from earlier tasks into the selection rule~\citep{zhang2026molrsi}.

Methodologically the closest work to ours is RHO, which introduces the HELIX
reflective optimization framework we use and applies this recipe in
robotics~\citep{elmaaroufi2026rho}. Code-as-Policies showed that an LLM can
write robot programs by composing perception, planning and control primitives,
but recent systems rely on multi-turn code generation at test time, which
real-time control cannot afford. RHO instead evolves a neurosymbolic multi-file
policy repository at training time and achieves state-of-the-art results on
robotics benchmarks. Our kits are the same kind of artifact, evolved
by the same optimizer, in a very different domain, which suggests that evolving
a library of code for a task is a general strategy rather than one that suits a
single benchmark.

Kits differ from these in ways we find desirable for nucleic acid design.
First, a kit is scored directly against the objective, or against a proxy for
it, so the agent never runs during optimization. Evo-Harness compiles its
harness from the agent's own single-shot executions~\citep{wei2026evo},
and Co-Harness alternates harness edits with fine-tuning on trajectories the
improved harness generates~\citep{chen2026co}. Both must run the agent
to obtain a signal. Removing the agent from the loop is what makes a kit cheap
to evolve.

Second, a kit can be evolved whether or not the task has a verifier. The
induced libraries above all admit a component by checking it: DreamCoder
against input-output specifications~\citep{ellis2021dreamcoder}, Voyager when a
self-verification module confirms the task is complete~\citep{wang2023voyager},
LATM when a tool passes unit tests on validation
samples~\citep{cai2024large}, and CRAFT after a validation step ensuring
correctness~\citep{yuan2024craft}. TroVE needs no supervision at all but
selects programs by agreement among sampled
solutions~\citep{wang2024trove}, which assumes the task has one answer those
samples converge on. RHO queries a live environment for a shaped reward and
selects on a held-out validation set~\citep{elmaaroufi2026rho}. ASO potency and
toxicity offer none of these. We therefore score kit components against
measured data, and against a subtask or proxy when the objective cannot be
queried at all.

Third, a kit mixes code the optimizer wrote for the task with fitted models
and calls into existing software. The induced libraries above hold functions
alone, and DreamCoder's neural model guides search over its library rather than
scoring candidates~\citep{ellis2021dreamcoder}. MolRSI does fit models, but its
proposals replace a method, change how components are combined, or adjust
parameter settings~\citep{zhang2026molrsi}. A kit can also hold algorithms the
optimizer wrote from scratch; for example our TF binding kit is a fitted scorer over sequence motifs,
DNA shape and duplex thermodynamics and our inverse folding kit writes novel search procedures.

Fourth, a kit is evolved rather than assembled by hand. Biomni's tool library
was curated against a checklist requiring documentation and a passing test case
for every tool~\citep{huang2025biomni}. We supply general-purpose and
domain-specific components and let the optimizer compose them.

Finally, our kits are used by an agent rather than solely run as a finished system. A
RHO repository is deployed as the policy, or it defines the prompting and tool
interface of an LLM that stays in the control loop~\citep{elmaaroufi2026rho},
and a MolRSI workflow is executed to screen or generate
candidates~\citep{zhang2026molrsi}. In both, agents build the artifact, which is then primarily run as a standalone program. RHO does provide an example of evolving a harness that runs with an agent.
A kit is instead called, read, and
recombined by an agent that did not build it. We find that in our tasks, the kitted agent
outperforms both the agent and kit alone. The handoff is also what
makes a proxy-evolved kit usable at all: a kit scored against a subtask or a
proxy is not itself a design procedure for the task, so an agent is needed to
search with it.

\section{Discussion}
Here we introduce auto-evolved kits, LLM-optimized libraries of code that help an agent solve a challenging task. In the context of nucleic acids, we see that kits develop a number of domain-specific programs that find use on their own. But they primarily thrive when orchestrated by an agent, which can run, edit, and recombine parts of the kit to specify it to a particular problem. Doing so enables capabilities beyond the kit and agent alone and can apply to problems where evolving the kit directly for a task is not possible due to lack of a judge.

We hypothesize that the notion of kits has broad utility, not just for nucleic acid design. Moreover, we believe our specific kit-building recipe and its use of reflective optimization can be directly applied to other domains. The ever-growing number of open-source, domain-specific software packages provides ample material for kit development.

\section*{Acknowledgments}
We thank Professor Rhiju Das for suggesting the problem of inverse RNA folding and supporting our endeavor on it. Prof. Das additionally provided access to the Eterna puzzles and a verifier for our solutions. We also thank the members of the Fu and Zaharia labs for valuable discussions and insights.

\bibliography{iclr2027_conference}

@article{leppek2022combinatorial,
  title={Combinatorial optimization of mRNA structure, stability, and translation for RNA-based therapeutics},
  author={Leppek, Kathrin and Byeon, Gun Woo and Kladwang, Wipapat and Wayment-Steele, Hannah K and Kerr, Craig H and Xu, Adele F and Kim, Do Soon and Topkar, Ved V and Choe, Christian and Rothschild, Daphna and others},
  journal={Nature communications},
  volume={13},
  number={1},
  pages={1536},
  year={2022},
  publisher={Nature Publishing Group UK, London}
}

@article{yamagami2019design,
  title={Design of highly active double-pseudoknotted ribozymes: a combined computational and experimental study},
  author={Yamagami, Ryota and Kayedkhordeh, Mohammad and Mathews, David H and Bevilacqua, Philip C},
  journal={Nucleic acids research},
  volume={47},
  number={1},
  pages={29--42},
  year={2019},
  publisher={Oxford University Press}
}

@article{bonnet2020designing,
  title={Designing RNA secondary structures is hard},
  author={Bonnet, {\'E}douard and Rz{\k{a}}{\.z}ewski, Pawe{\l} and Sikora, Florian},
  journal={Journal of Computational Biology},
  volume={27},
  number={3},
  pages={302--316},
  year={2020},
  publisher={SAGE Publications, Sage CA: Los Angeles, CA}
}

@article{lee2014rna,
  title={RNA design rules from a massive open laboratory},
  author={Lee, Jeehyung and Kladwang, Wipapat and Lee, Minjae and Cantu, Daniel and Azizyan, Martin and Kim, Hanjoo and Limpaecher, Alex and Gaikwad, Snehal and Yoon, Sungroh and Treuille, Adrien and others},
  journal={Proceedings of the National Academy of Sciences},
  volume={111},
  number={6},
  pages={2122--2127},
  year={2014},
  publisher={National Academy of Sciences}
}

@article{koodli2021redesigning,
  title={Redesigning the Eterna100 RNA design benchmark for the Vienna 2 folding engine},
  author={Koodli, Rohan V and Rudolfs, Boris and Romano, Jonathan and Wayment-Steele, Hannah K and Dunlap IV, William A and Eterna Participants and Das, Rhiju},
  journal={BioRxiv},
  pages={2021--08},
  year={2021},
  publisher={Cold Spring Harbor Laboratory}
}

@article{anderson2016principles,
  title={Principles for predicting RNA secondary structure design difficulty},
  author={Anderson-Lee, Jeff and Fisker, Eli and Kosaraju, Vineet and Wu, Michelle and Kong, Justin and Lee, Jeehyung and Lee, Minjae and Zada, Mathew and Treuille, Adrien and Das, Rhiju and others},
  journal={Journal of molecular biology},
  volume={428},
  number={5},
  pages={748--757},
  year={2016},
  publisher={Elsevier}
}

@article{hofacker2003vienna,
  title={Vienna RNA secondary structure server},
  author={Hofacker, Ivo L},
  journal={Nucleic acids research},
  volume={31},
  number={13},
  pages={3429--3431},
  year={2003},
  publisher={Oxford University Press}
}

@article{lorenz2011viennarna,
  title={ViennaRNA Package 2.0},
  author={Lorenz, Ronny and Bernhart, Stephan H and H{\"o}ner zu Siederdissen, Christian and Tafer, Hakim and Flamm, Christoph and Stadler, Peter F and Hofacker, Ivo L},
  journal={Algorithms for molecular biology},
  volume={6},
  number={1},
  pages={26},
  year={2011},
  publisher={Springer}
}

@article{reuter2010rnastructure,
  title={RNAstructure: software for RNA secondary structure prediction and analysis},
  author={Reuter, Jessica S and Mathews, David H},
  journal={BMC bioinformatics},
  volume={11},
  number={1},
  pages={129},
  year={2010},
  publisher={Springer}
}

@article{wayment2022rna,
  title={RNA secondary structure packages evaluated and improved by high-throughput experiments},
  author={Wayment-Steele, Hannah K and Kladwang, Wipapat and Strom, Alexandra I and Lee, Jeehyung and Treuille, Adrien and Becka, Alex and Eterna Participants and Das, Rhiju},
  journal={Nature methods},
  volume={19},
  number={10},
  pages={1234--1242},
  year={2022},
  publisher={Nature Publishing Group US, New York}
}

@article{portela2018nemo,
  title={An unexpectedly effective Monte Carlo technique for the RNA inverse folding problem},
  author={Portela, Fernando},
  journal={BioRxiv},
  pages={345587},
  year={2018},
  publisher={Cold Spring Harbor Laboratory}
}

@article{cazenave2026montparnasse,
  title={The Montparnasse Algorithm for RNA Design},
  author={Cazenave, Tristan},
  journal={arXiv preprint arXiv:2606.07562},
  year={2026}
}

@article{wirecki2024desirna,
  title={DesiRNA: structure-based design of RNA sequences with a replica exchange Monte Carlo approach},
  author={Wirecki, Tomasz K and Lach, Grzegorz and Badepally, Nagendar Goud and Moafinejad, S Naeim and Jaryani, Farhang and Klaudel, Gaja and Nec, Kalina and Baulin, Eugene F and Bujnicki, Janusz M},
  journal={Nucleic Acids Research},
  volume={53},
  number={2},
  pages={gkae1306},
  year={2025},
  publisher={Oxford University Press}
}

@article{shi2018sentrna,
  title={SentRNA: Improving computational RNA design by incorporating a prior of human design strategies},
  author={Shi, Jade and Das, Rhiju and Pande, Vijay S},
  journal={arXiv preprint arXiv:1803.03146},
  year={2018}
}

@article{koodli2019eternabrain,
  title={EternaBrain: automated RNA design through move sets and strategies from an internet-scale RNA videogame},
  author={Koodli, Rohan V and Keep, Benjamin and Coppess, Katherine R and Portela, Fernando and Eterna participants and Das, Rhiju},
  journal={PLoS computational biology},
  volume={15},
  number={6},
  pages={e1007059},
  year={2019},
  publisher={Public Library of Science, San Francisco, CA USA}
}

@article{runge2018learning,
  title={Learning to design RNA},
  author={Runge, Frederic and Stoll, Danny and Falkner, Stefan and Hutter, Frank},
  journal={arXiv preprint arXiv:1812.11951},
  year={2018}
}

@inproceedings{trabucco2022design,
  title={Design-bench: Benchmarks for data-driven offline model-based optimization},
  author={Trabucco, Brandon and Geng, Xinyang and Kumar, Aviral and Levine, Sergey},
  booktitle={International Conference on Machine Learning},
  pages={21658--21676},
  year={2022},
  organization={PMLR}
}

@article{barrera2016survey,
  title={Survey of variation in human transcription factors reveals prevalent DNA binding changes},
  author={Barrera, Luis A and Vedenko, Anastasia and Kurland, Jesse V and Rogers, Julia M and Gisselbrecht, Stephen S and Rossin, Elizabeth J and Woodard, Jaie and Mariani, Luca and Kock, Kian Hong and Inukai, Sachi and others},
  journal={Science},
  volume={351},
  number={6280},
  pages={1450--1454},
  year={2016},
  publisher={American Association for the Advancement of Science}
}

@article{zhou2013dnashape,
  title={DNAshape: a method for the high-throughput prediction of DNA structural features on a genomic scale},
  author={Zhou, Tianyin and Yang, Lin and Lu, Yan and Dror, Iris and Dantas Machado, Ana Carolina and Ghane, Tahereh and Di Felice, Rosa and Rohs, Remo},
  journal={Nucleic acids research},
  volume={41},
  number={W1},
  pages={W56--W62},
  year={2013},
  publisher={Oxford University Press}
}

@article{chiu2016dnashaper,
  title={DNAshapeR: an R/Bioconductor package for DNA shape prediction and feature encoding},
  author={Chiu, Tsu-Pei and Comoglio, Federico and Zhou, Tianyin and Yang, Lin and Paro, Renato and Rohs, Remo},
  journal={Bioinformatics},
  volume={32},
  number={8},
  pages={1211--1213},
  year={2016},
  publisher={Oxford University Press}
}

@article{chiu2017genome,
  title={Genome-wide prediction of minor-groove electrostatic potential enables biophysical modeling of protein--DNA binding},
  author={Chiu, Tsu-Pei and Rao, Satyanarayan and Mann, Richard S and Honig, Barry and Rohs, Remo},
  journal={Nucleic acids research},
  volume={45},
  number={21},
  pages={12565--12576},
  year={2017},
  publisher={Oxford University Press}
}

@article{santalucia1998unified,
  title={A unified view of polymer, dumbbell, and oligonucleotide DNA nearest-neighbor thermodynamics},
  author={SantaLucia Jr, John},
  journal={Proceedings of the National Academy of Sciences},
  volume={95},
  number={4},
  pages={1460--1465},
  year={1998},
  publisher={The National Academy of Sciences}
}

@article{kim2025offline,
  title={Offline model-based optimization: Comprehensive review},
  author={Kim, Minsu and Gu, Jiayao and Yuan, Ye and Yun, Taeyoung and Liu, Zixuan and Bengio, Yoshua and Chen, Can},
  journal={arXiv preprint arXiv:2503.17286},
  year={2025}
}

@inproceedings{brookes2019conditioning,
  title={Conditioning by adaptive sampling for robust design},
  author={Brookes, David and Park, Hahnbeom and Listgarten, Jennifer},
  booktitle={International conference on machine learning},
  pages={773--782},
  year={2019},
  organization={PMLR}
}

@article{fannjiang2020autofocused,
  title={Autofocused oracles for model-based design},
  author={Fannjiang, Clara and Listgarten, Jennifer},
  journal={Advances in Neural Information Processing Systems},
  volume={33},
  pages={12945--12956},
  year={2020}
}

@article{kumar2020model,
  title={Model inversion networks for model-based optimization},
  author={Kumar, Aviral and Levine, Sergey},
  journal={Advances in neural information processing systems},
  volume={33},
  pages={5126--5137},
  year={2020}
}

@article{williams1992simple,
  title={Simple statistical gradient-following algorithms for connectionist reinforcement learning},
  author={Williams, Ronald J},
  journal={Machine learning},
  volume={8},
  number={3},
  pages={229--256},
  year={1992},
  publisher={Springer}
}

@inproceedings{trabucco2021conservative,
  title={Conservative objective models for effective offline model-based optimization},
  author={Trabucco, Brandon and Kumar, Aviral and Geng, Xinyang and Levine, Sergey},
  booktitle={International Conference on Machine Learning},
  pages={10358--10368},
  year={2021},
  organization={PMLR}
}

@article{hansen2001completely,
  title={Completely derandomized self-adaptation in evolution strategies},
  author={Hansen, Nikolaus and Ostermeier, Andreas},
  journal={Evolutionary computation},
  volume={9},
  number={2},
  pages={159--195},
  year={2001},
  publisher={MIT Press}
}

@article{chen2022bidirectional,
  title={Bidirectional learning for offline infinite-width model-based optimization},
  author={Chen, Can and Zhang, Yingxueff and Fu, Jie and Liu, Xue Steve and Coates, Mark},
  journal={Advances in Neural Information Processing Systems},
  volume={35},
  pages={29454--29467},
  year={2022}
}

@article{kim2023bootstrapped,
  title={Bootstrapped training of score-conditioned generator for offline design of biological sequences},
  author={Kim, Minsu and Berto, Federico and Ahn, Sungsoo and Park, Jinkyoo},
  journal={Advances in Neural Information Processing Systems},
  volume={36},
  pages={67643--67661},
  year={2023}
}

@article{dao2026root,
  title={Root: Rethinking offline optimization as distributional translation via probabilistic bridge},
  author={Dao, Cuong and Nguyen, Phi Le and Thao Nguyen, Truong and Hoang, Nghia and others},
  journal={Advances in Neural Information Processing Systems},
  volume={38},
  pages={98783--98817},
  year={2026}
}

@inproceedings{yu2026noisier,
  title={``Noisier'’Noise Contrastive Estimation is (Almost) Maximum Likelihood},
  author={Yu, Peiyu and Zhang, Dinghuai and He, Hengzhi and Ma, Xiaojian and Xie, Sirui and Miao, Ruiyao and Lu, Yifan and Zhang, Yasi and Kong, Deqian and Gao, Ruiqi and others},
  booktitle={International Conference on Learning Representations},
  volume={2026},
  pages={150131--150170},
  year={2026}
}

@article{william1933likelihood,
  title={On the likelihood that one unknown probability exceeds another in view of the evidence of two samples},
  author={William, R Thompson and others},
  journal={Biometrika},
  volume={25},
  number={3/4},
  pages={285--294},
  year={1933}
}

@article{jones1998efficient,
  title={Efficient global optimization of expensive black-box functions},
  author={Jones, Donald R and Schonlau, Matthias and Welch, William J},
  journal={Journal of Global optimization},
  volume={13},
  number={4},
  pages={455--492},
  year={1998},
  publisher={Springer}
}

@article{vorontsov2024hocomoco,
  title={HOCOMOCO in 2024: a rebuild of the curated collection of binding models for human and mouse transcription factors},
  author={Vorontsov, Ilya E and Eliseeva, Irina A and Zinkevich, Arsenii and Nikonov, Mikhail and Abramov, Sergey and Boytsov, Alexandr and Kamenets, Vasily and Kasianova, Alexandra and Kolmykov, Semyon and Yevshin, Ivan S and others},
  journal={Nucleic acids research},
  volume={52},
  number={D1},
  pages={D154--D163},
  year={2024},
  publisher={Oxford University Press}
}

@article{hill2026accurately,
  title={Accurately modelling RNase H-mediated antisense oligonucleotide efficacy},
  author={Hill, Barney and Jaques, Maisie R and Nair, Remya R and Whiffin, Nicola and Wood, Matthew JA and Sanders, Stephan J and Oliver, Peter L and Hill, Alyssa C and Rinaldi, Carlo},
  journal={Molecular Therapy Nucleic Acids},
  year={2026},
  publisher={Elsevier}
}

@article{penic2025rinalmo,
  title={RiNALMo: general-purpose RNA language models can generalize well on structure prediction tasks},
  author={Peni{\'c}, Rafael Josip and Vla{\v{s}}i{\'c}, Tin and Huber, Roland G and Wan, Yue and {\v{S}}iki{\'c}, Mile},
  journal={Nature Communications},
  volume={16},
  number={1},
  pages={5671},
  year={2025},
  publisher={Nature Publishing Group UK, London}
}

@article{rotrattanadumrong2026oligogym,
  title={OligoGym: Curated Datasets and Benchmarks for Oligonucleotide Drug Discovery},
  author={Rotrattanadumrong, Rachapun and De Donno, Carlo},
  journal={Advances in Neural Information Processing Systems},
  volume={38},
  year={2026}
}

@article{sugimoto1995thermodynamic,
  title={Thermodynamic parameters to predict stability of RNA/DNA hybrid duplexes},
  author={Sugimoto, Naoki and Nakano, Shu-ichi and Katoh, Misa and Matsumura, Akiko and Nakamuta, Hiroyuki and Ohmichi, Tatsuo and Yoneyama, Mari and Sasaki, Muneo},
  journal={Biochemistry},
  volume={34},
  number={35},
  pages={11211--11216},
  year={1995},
  publisher={ACS Publications}
}

@article{kierzek2006nearest,
  title={Nearest neighbor parameters for Watson-Crick complementary heteroduplexes formed between 2'-O-methyl RNA and RNA oligonucleotides},
  author={Kierzek, Elzbieta and Mathews, David H and Ciesielska, Anna and Turner, Douglas H and Kierzek, Ryszard},
  journal={Nucleic Acids Research},
  volume={34},
  number={13},
  pages={3609--3614},
  year={2006},
  publisher={Oxford University Press}
}

@article{wang2022developing,
  title={Developing predictive hybridization models for phosphorothioate oligonucleotides using high-resolution melting},
  author={Wang, Siyuan S and Xiong, Erhu and Bhadra, Sanchita and Ellington, Andrew D},
  journal={Plos one},
  volume={17},
  number={5},
  pages={e0268575},
  year={2022},
  publisher={Public Library of Science, San Francisco, CA USA}
}

@article{altschul1990basic,
  title={Basic local alignment search tool},
  author={Altschul, Stephen F and Gish, Warren and Miller, Webb and Myers, Eugene W and Lipman, David J},
  journal={Journal of molecular biology},
  volume={215},
  number={3},
  pages={403--410},
  year={1990},
  publisher={Elsevier}
}

@article{frankish2023gencode,
  title={GENCODE: reference annotation for the human and mouse genomes in 2023},
  author={Frankish, Adam and Carbonell-Sala, S{\'\i}lvia and Diekhans, Mark and Jungreis, Irwin and Loveland, Jane E and Mudge, Jonathan M and Sisu, Cristina and Wright, James C and Arnan, Carme and Barnes, If and others},
  journal={Nucleic acids research},
  volume={51},
  number={D1},
  pages={D942--D949},
  year={2023},
  publisher={Oxford University Press}
}

@article{kielpinski2017rnase,
  title={RNase H sequence preferences influence antisense oligonucleotide efficiency},
  author={Kie{\l}pi{\'n}ski, {\L}ukasz J and Hagedorn, Peter H and Lindow, Morten and Vinther, Jeppe},
  journal={Nucleic acids research},
  volume={45},
  number={22},
  pages={12932--12944},
  year={2017},
  publisher={Oxford University Press}
}

@article{lu2008oligowalk,
  title={OligoWalk: an online siRNA design tool utilizing hybridization thermodynamics},
  author={Lu, Zhi John and Mathews, David H},
  journal={Nucleic acids research},
  volume={36},
  number={suppl\_2},
  pages={W104--W108},
  year={2008},
  publisher={Oxford University Press}
}

@article{hagedorn2017managing,
  title={Managing the sequence-specificity of antisense oligonucleotides in drug discovery},
  author={Hagedorn, Peter H and Hansen, Bo R and Koch, Troels and Lindow, Morten},
  journal={Nucleic Acids Research},
  volume={45},
  number={5},
  pages={2262--2282},
  year={2017},
  publisher={Oxford University Press}
}

@article{papargyri2020chemical,
  title={Chemical diversity of locked nucleic acid-modified antisense oligonucleotides allows optimization of pharmaceutical properties},
  author={Papargyri, Natalia and Pontoppidan, Malene and Andersen, Mikael R and Koch, Troels and Hagedorn, Peter H},
  journal={Molecular Therapy Nucleic Acids},
  volume={19},
  pages={706--717},
  year={2020},
  publisher={Elsevier}
}

@article{hwang2024asoptimizer,
  title={ASOptimizer: Optimizing antisense oligonucleotides through deep learning for IDO1 gene regulation},
  author={Hwang, Gyeongjo and Kwon, Mincheol and Seo, Dongjin and Kim, Dae Hoon and Lee, Daehwan and Lee, Kiwon and Kim, Eunyoung and Kang, Mingeun and Ryu, Jin-Hyeob},
  journal={Molecular Therapy Nucleic Acids},
  volume={35},
  number={2},
  year={2024},
  publisher={Elsevier}
}

@article{liu2026asocompass,
  title={ASOCompass: Context-and Chemistry-Aware Activity Prediction for Transferable Antisense Oligonucleotide Screening},
  author={Liu, Shuyu and Zhuo, Jin and Lei, Shuchang and Wu, Tianhao and Han, Jiaxuan and Wu, Chaoyi and Wang, Yanfeng and Xie, Weidi},
  journal={bioRxiv},
  pages={2026--08},
  year={2026},
  publisher={Cold Spring Harbor Laboratory}
}

@article{chiba2021eskip,
  title={eSkip-Finder: a machine learning-based web application and database to identify the optimal sequences of antisense oligonucleotides for exon skipping},
  author={Chiba, Shuntaro and Lim, Kenji Rowel Q and Sheri, Narin and Anwar, Saeed and Erkut, Esra and Shah, Md Nur Ahad and Aslesh, Tejal and Woo, Stanley and Sheikh, Omar and Maruyama, Rika and others},
  journal={Nucleic Acids Research},
  volume={49},
  number={W1},
  pages={W193--W198},
  year={2021},
  publisher={Oxford University Press}
}

@article{chen2026clinaso,
  title={ClinASO: An open-source platform for rapid drug discovery of gapmer antisense oligonucleotides},
  author={Chen, Shunkai and Liu, Hao and Cong, Dezi and Dong, Ao and Wang, Yuhang and Bi, Jingyi and Guo, Shijie and Yang, Juan and Wang, Xiaolei and Ren, Guiping and others},
  journal={Molecular Therapy Nucleic Acids},
  volume={37},
  number={2},
  year={2026},
  publisher={Elsevier}
}

@article{sciabola2021pfred,
  title={PFRED: A computational platform for siRNA and antisense oligonucleotides design},
  author={Sciabola, Simone and Xi, Hualin and Cruz, Dario and Cao, Qing and Lawrence, Christine and Zhang, Tianhong and Rotstein, Sergio and Hughes, Jason D and Caffrey, Daniel R and Stanton, Robert V},
  journal={PLoS One},
  volume={16},
  number={1},
  pages={e0238753},
  year={2021},
  publisher={Public Library of Science, San Francisco, CA USA}
}

@article{kimi2025asog,
  title     = {{ASOG}: AntiSense Oligonucleotide Generator},
  author    = {Kimi, Jonah and Korczak, Patricia and Vialet, Brune and Roubin, Eric and Barth{\'e}l{\'e}my, Philippe and Campagne, S{\'e}bastien and Malard, Florian},
  journal   = {Computational and Structural Biotechnology Journal},
  volume    = {27},
  pages     = {4145--4150},
  year      = {2025},
  doi       = {10.1016/j.csbj.2025.09.022},
  url       = {https://spj.science.org/doi/abs/10.1016/j.csbj.2025.09.022}
}

@article{rosen1993mutations,
  title={Mutations in Cu/Zn superoxide dismutase gene are associated with familial amyotrophic lateral sclerosis},
  author={Rosen, Daniel R and Siddique, Teepu and Patterson, David and Figlewicz, Denise A and Sapp, Peter and Hentati, Afif and Donaldson, Deirdre and Goto, Jun and O'Regan, Jeremiah P and Deng, Han-Xiang and others},
  journal={Nature},
  volume={362},
  number={6415},
  pages={59--62},
  year={1993},
  publisher={Nature Publishing Group UK, London}
}

@article{miller2022trial,
  title={Trial of antisense oligonucleotide tofersen for SOD1 ALS},
  author={Miller, Timothy M and Cudkowicz, Merit E and Genge, Angela and Shaw, Pamela J and Sobue, Gen and Bucelli, Robert C and Chi{\`o}, Adriano and Van Damme, Philip and Ludolph, Albert C and Glass, Jonathan D and others},
  journal={New England Journal of Medicine},
  volume={387},
  number={12},
  pages={1099--1110},
  year={2022},
  publisher={Mass Medical Soc}
}

@article{hagedorn2018identifying,
  title={Identifying and avoiding off-target effects of RNase H-dependent antisense oligonucleotides in mice},
  author={Hagedorn, Peter H and Pontoppidan, Malene and Bisgaard, Tina S and Berrera, Marco and Dieckmann, Andreas and Ebeling, Martin and M{\o}ller, Marianne R and Hudlebusch, Heidi and Jensen, Marianne L and Hansen, Henrik F and others},
  journal={Nucleic acids research},
  volume={46},
  number={11},
  pages={5366--5380},
  year={2018},
  publisher={Oxford University Press}
}

@article{bates1999antiproliferative,
  title={Antiproliferative activity of G-rich oligonucleotides correlates with protein binding},
  author={Bates, Paula J and Kahlon, Jasbir B and Thomas, Shelia D and Trent, John O and Miller, Donald M},
  journal={Journal of Biological Chemistry},
  volume={274},
  number={37},
  pages={26369--26377},
  year={1999},
  publisher={Elsevier}
}

@inproceedings{agrawal2026gepa,
  title={Gepa: Reflective prompt evolution can outperform reinforcement learning},
  author={Agrawal, Lakshya A and Tan, Shangyin and Soylu, Dilara and Ziems, Noah and Khare, Rishi and Opsahl-Ong, Krista and Singhvi, Arnav and Shandilya, Herumb and Ryan, Michael J and Jiang, Meng and others},
  booktitle={International Conference on Learning Representations},
  volume={2026},
  pages={8479--8565},
  year={2026}
}

@inproceedings{agrawal2026optimize_anything,
  title={optimize\_anything: Unified Text Optimization can Outperform Specialized Systems},
  author={Agrawal, Lakshya A and Lee, Donghyun and Tan, Shangyin and Ma, Wenjie and Elmaaroufi, Karim and Sandadi, Rohit and Seshia, Sanjit A and Sen, Koushik and Klein, Dan and Stoica, Ion and others},
  booktitle={Proceedings of the ACM Conference on AI and Agentic Systems},
  pages={1--16},
  year={2026}
}

@article{elmaaroufi2026rho,
  title={RHO: Your Coding Agent is Secretly a Roboticist},
  author={Elmaaroufi, Karim and Svegliato, Justin and Kalade, Sarunas and Schelle, Graham and Seshia, Sanjit A and Zaharia, Matei},
  journal={arXiv preprint arXiv:2606.16458},
  year={2026}
}

@inproceedings{pryzant2023automatic,
  title={Automatic prompt optimization with “gradient descent” and beam search},
  author={Pryzant, Reid and Iter, Dan and Li, Jerry and Lee, Yin and Zhu, Chenguang and Zeng, Michael},
  booktitle={Proceedings of the 2023 conference on empirical methods in natural language processing},
  pages={7957--7968},
  year={2023}
}

@article{yuksekgonul2024textgrad,
  title={Textgrad: Automatic" differentiation" via text},
  author={Yuksekgonul, Mert and Bianchi, Federico and Boen, Joseph and Liu, Sheng and Huang, Zhi and Guestrin, Carlos and Zou, James},
  journal={arXiv preprint arXiv:2406.07496},
  year={2024}
}

@inproceedings{zhang2024proagent,
  title={Proagent: building proactive cooperative agents with large language models},
  author={Zhang, Ceyao and Yang, Kaijie and Hu, Siyi and Wang, Zihao and Li, Guanghe and Sun, Yihang and Zhang, Cheng and Zhang, Zhaowei and Liu, Anji and Zhu, Song-Chun and others},
  booktitle={Proceedings of the AAAI Conference on Artificial Intelligence},
  volume={38},
  pages={17591--17599},
  year={2024}
}

@article{fernando2023promptbreeder,
  title={Promptbreeder: Self-referential self-improvement via prompt evolution},
  author={Fernando, Chrisantha and Banarse, Dylan and Michalewski, Henryk and Osindero, Simon and Rockt{\"a}schel, Tim},
  journal={arXiv preprint arXiv:2309.16797},
  year={2023}
}

@inproceedings{khattab2024dspy,
  title={Dspy: Compiling declarative language model calls into state-of-the-art pipelines},
  author={Khattab, Omar and Singhvi, Arnav and Maheshwari, Paridhi and Zhang, Zhiyuan and Santhanam, Keshav and Haq, Saiful and Sharma, Ashutosh and Joshi, Thomas and Moazam, Hanna and Miller, Heather and others},
  booktitle={International Conference on Learning Representations},
  volume={2024},
  pages={54928--54958},
  year={2024}
}

@inproceedings{opsahl2024optimizing,
  title={Optimizing instructions and demonstrations for multi-stage language model programs},
  author={Opsahl-Ong, Krista and Ryan, Michael J and Purtell, Josh and Broman, David and Potts, Christopher and Zaharia, Matei and Khattab, Omar},
  booktitle={Proceedings of the 2024 Conference on Empirical Methods in Natural Language Processing},
  pages={9340--9366},
  year={2024}
}

@article{romera2024mathematical,
  title={Mathematical discoveries from program search with large language models},
  author={Romera-Paredes, Bernardino and Barekatain, Mohammadamin and Novikov, Alexander and Balog, Matej and Kumar, M Pawan and Dupont, Emilien and Ruiz, Francisco JR and Ellenberg, Jordan S and Wang, Pengming and Fawzi, Omar and others},
  journal={Nature},
  volume={625},
  number={7995},
  pages={468--475},
  year={2024},
  publisher={Nature Publishing Group UK, London}
}

@article{novikov2025alphaevolve,
  title={Alphaevolve: A coding agent for scientific and algorithmic discovery},
  author={Novikov, Alexander and V{\~u}, Ng{\^a}n and Eisenberger, Marvin and Dupont, Emilien and Huang, Po-Sen and Wagner, Adam Zsolt and Shirobokov, Sergey and Kozlovskii, Borislav and Ruiz, Francisco JR and Mehrabian, Abbas and others},
  journal={arXiv preprint arXiv:2506.13131},
  year={2025}
}

@inproceedings{lange2026shinkaevolve,
  title={Shinkaevolve: Towards open-ended and sample-efficient program evolution},
  author={Lange, Robert and Imajuku, Yuki and Cetin, Edoardo},
  booktitle={International Conference on Learning Representations},
  volume={2026},
  pages={74026--74078},
  year={2026}
}

@inproceedings{liu2024evolution,
  title={Evolution of Heuristics: Towards Efficient Automatic Algorithm Design Using Large Language Model},
  author={Liu, Fei and Tong, Xialiang and Yuan, Mingxuan and Lin, Xi and Luo, Fu and Wang, Zhenkun and Lu, Zhichao and Zhang, Qingfu},
  booktitle={Proceedings of the 41st International Conference on Machine Learning (ICML)},
  pages={32201--32223},
  year={2024},
  organization={PMLR}
}

@inproceedings{ye2024reevo,
  title={ReEvo: Large Language Models as Hyper-Heuristics with Reflective Evolution},
  author={Ye, Haoran and Wang, Jiarui and Cao, Zhiguang and Berto, Federico and Hua, Chuanbo and Kim, Haeyeon and Park, Jinkyoo and Song, Guojie},
  booktitle={Advances in Neural Information Processing Systems},
  volume={37},
  pages={43571--43608},
  year={2024}
}

@inproceedings{hu2025automated,
  title={Automated design of agentic systems},
  author={Hu, Shengran and Lu, Cong and Clune, Jeff},
  booktitle={International Conference on Learning Representations},
  volume={2025},
  pages={21344--21377},
  year={2025}
}

@inproceedings{zhang2025aflow,
  title={Aflow: Automating agentic workflow generation},
  author={Zhang, Jiayi and Xiang, Jinyu and Yu, Zhaoyang and Teng, Fengwei and Chen, Xionghui and Chen, Jiaqi and Zhuge, Mingchen and Cheng, Xin and Hong, Sirui and Wang, Jinlin and others},
  booktitle={International Conference on Learning Representations},
  volume={2025},
  pages={34040--34077},
  year={2025}
}

@article{shinn2023reflexion,
  title={Reflexion: Language agents with verbal reinforcement learning},
  author={Shinn, Noah and Cassano, Federico and Gopinath, Ashwin and Narasimhan, Karthik and Yao, Shunyu},
  journal={Advances in neural information processing systems},
  volume={36},
  pages={8634--8652},
  year={2023}
}

@article{madaan2023self,
  title={Self-refine: Iterative refinement with self-feedback},
  author={Madaan, Aman and Tandon, Niket and Gupta, Prakhar and Hallinan, Skyler and Gao, Luyu and Wiegreffe, Sarah and Alon, Uri and Dziri, Nouha and Prabhumoye, Shrimai and Yang, Yiming and others},
  journal={Advances in neural information processing systems},
  volume={36},
  pages={46534--46594},
  year={2023}
}

@inproceedings{wei2026evo,
  title={Evo-harness: Context-to-harness skill compilation for self-evolving agents},
  author={Wei, Tianxin and Shi, Zhan and Lin, Minhua and He, Bing and Liu, Zewen and Sang, Yisi and Bei, Yuanchen and Ning, Xuying and Zou, Jiaru and Li, Ting-Wei and others},
  booktitle={Proceedings of the 2026 Conference on Empirical Methods in Natural Language Processing},
  pages={22343--22358},
  year={2026}
}

@article{chen2026co,
  title={Co-Harness: Co-evolving harnesses and model weights for LLM agents},
  author={Chen, Zhengyu and Xiao, Teng and Zhu, Huaisheng and Yuan, Yige and Zhang, Luan and Wang, Jingang},
  journal={arXiv preprint arXiv:2607.22688},
  year={2026}
}

@article{xu2026agent,
  title={Agent skills for large language models: Architecture, acquisition, security, and the path forward},
  author={Xu, Renjun and Yan, Yang},
  journal={arXiv preprint arXiv:2602.12430},
  year={2026}
}

@article{jiang2026sok,
  title={SoK: Agentic Skills--Beyond Tool Use in LLM Agents},
  author={Jiang, Yanna and Li, Delong and Deng, Haiyu and Ma, Baihe and Wang, Xu and Wang, Qin and Yu, Guangsheng},
  journal={arXiv preprint arXiv:2602.20867},
  year={2026}
}

@article{jiang2026demystifying,
  title={Demystifying Agent Skills: Why They Work-Until They Don't},
  author={Jiang, Zhiyuan and Huang, Fangrui and Xing, Hanwen and Wu, Xander and Gao, Yipeng and Cao, Rui and Wang, Mengdi and Liu, Shilong and Li, Yijiang},
  journal={arXiv preprint arXiv:2608.14036},
  year={2026}
}

@inproceedings{ellis2021dreamcoder,
  title={Dreamcoder: Bootstrapping inductive program synthesis with wake-sleep library learning},
  author={Ellis, Kevin and Wong, Catherine and Nye, Maxwell and Sabl{\'e}-Meyer, Mathias and Morales, Lucas and Hewitt, Luke and Cary, Luc and Solar-Lezama, Armando and Tenenbaum, Joshua B},
  booktitle={Proceedings of the 42nd acm sigplan international conference on programming language design and implementation},
  pages={835--850},
  year={2021}
}

@article{wang2023voyager,
  title={Voyager: An open-ended embodied agent with large language models},
  author={Wang, Guanzhi and Xie, Yuqi and Jiang, Yunfan and Mandlekar, Ajay and Xiao, Chaowei and Zhu, Yuke and Fan, Linxi and Anandkumar, Anima},
  journal={arXiv preprint arXiv:2305.16291},
  year={2023}
}

@inproceedings{cai2024large,
  title={Large language models as tool makers},
  author={Cai, Tianle and Wang, Xuezhi and Ma, Tengyu and Chen, Xinyun and Zhou, Denny},
  booktitle={International Conference on Learning Representations},
  volume={2024},
  pages={54067--54089},
  year={2024}
}

@article{wang2024trove,
  title={Trove: Inducing verifiable and efficient toolboxes for solving programmatic tasks},
  author={Wang, Zhiruo and Fried, Daniel and Neubig, Graham},
  journal={arXiv preprint arXiv:2401.12869},
  year={2024}
}

@inproceedings{yuan2024craft,
  title={Craft: Customizing llms by creating and retrieving from specialized toolsets},
  author={Yuan, Lifan and Chen, Yangyi and Wang, Xingyao and Fung, Yi and Peng, Hao and Ji, Heng},
  booktitle={International Conference on Learning Representations},
  volume={2024},
  pages={40097--40125},
  year={2024}
}

@article{huang2025biomni,
  title={Biomni: A general-purpose biomedical ai agent},
  author={Huang, Kexin and Zhang, Serena and Wang, Hanchen and Qu, Yuanhao and Lu, Yingzhou and Roohani, Yusuf and Li, Ryan and Qiu, Lin and Li, Gavin and Zhang, Junze and others},
  journal={biorxiv},
  year={2025}
}

@article{zhang2026molrsi,
  title={MoLRSI: A Recursive Self-Improving AI agent for Molecular Discovery},
  author={Zhang, Yikun and Cheng, Xiwei and Yuan, Mingze and Zhang, Yu and Shim, Brian and Krishnan, Aarti and Rosen, Daniel and Sun, Kunyang and Wang, Yingze and Deng, Zhenfeng and others},
  journal={arXiv preprint arXiv:2610.39714},
  year={2026}
}

@article{finkel2017nusinersen,
  title={Nusinersen versus sham control in infantile-onset spinal muscular atrophy},
  author={Finkel, Richard S and Mercuri, Eugenio and Darras, Basil T and Connolly, Anne M and Kuntz, Nancy L and Kirschner, Janbernd and Chiriboga, Claudia A and Saito, Kayoko and Servais, Laurent and Tizzano, Eduardo and others},
  journal={New England Journal of Medicine},
  volume={377},
  number={18},
  pages={1723--1732},
  year={2017},
  publisher={Mass Medical Soc}
}

@article{adams2018patisiran,
  title={Patisiran, an RNAi therapeutic, for hereditary transthyretin amyloidosis},
  author={Adams, David and Gonzalez-Duarte, Alejandra and O’Riordan, William D and Yang, Chih-Chao and Ueda, Mitsuharu and Kristen, Arnt V and Tournev, Ivailo and Schmidt, Hartmut H and Coelho, Teresa and Berk, John L and others},
  journal={New england journal of medicine},
  volume={379},
  number={1},
  pages={11--21},
  year={2018},
  publisher={Mass Medical Soc}
}

@article{frangoul2024exagamglogene,
  title={Exagamglogene autotemcel for severe sickle cell disease},
  author={Frangoul, Haydar and Locatelli, Franco and Sharma, Akshay and Bhatia, Monica and Mapara, Markus and Molinari, Lyndsay and Wall, Donna and Liem, Robert I and Telfer, Paul and Shah, Ami J and others},
  journal={New England Journal of Medicine},
  volume={390},
  number={18},
  pages={1649--1662},
  year={2024},
  publisher={Mass Medical Soc}
}

@article{polack2020safety,
  title={Safety and efficacy of the BNT162b2 mRNA Covid-19 vaccine},
  author={Polack, Fernando P and Thomas, Stephen J and Kitchin, Nicholas and Absalon, Judith and Gurtman, Alejandra and Lockhart, Stephen and Perez, John L and P{\'e}rez Marc, Gonzalo and Moreira, Edson D and Zerbini, Cristiano and others},
  journal={New England journal of medicine},
  volume={383},
  number={27},
  pages={2603--2615},
  year={2020},
  publisher={Mass Medical Soc}
}
\bibliographystyle{iclr2027_conference}

\end{document}